%% file: iclr2027_conference.tex
\documentclass{article} 
\usepackage{iclr2027_conference,times}

\input{math_commands.tex}

\usepackage{hyperref}
\usepackage{url}
\usepackage{graphicx}
\usepackage{booktabs}
\usepackage{graphicx}
\usepackage{enumitem}
\usepackage{tablefootnote}

\usepackage[T1]{fontenc}
\usepackage[utf8]{inputenc}
\usepackage{amsmath}
\usepackage{booktabs}
\usepackage{tabularx}
\usepackage{array}
\usepackage{fvextra}

\usepackage{graphicx}
\usepackage{wrapfig}
\usepackage{multirow}

\newcolumntype{Y}{>{\raggedright\arraybackslash}X}

\DefineVerbatimEnvironment{PromptBlock}{Verbatim}{
  breaklines=true,
  breakanywhere=true,
  fontsize=\scriptsize,
  frame=single,
  framesep=2mm
}

\title{Search-ASR: Training Speech Agents to Search for Entity-Aware Speech Recognition}

\author{\parbox[t]{\dimexpr\textwidth-2\tabcolsep\relax}{\raggedright\normalfont\normalsize
\textbf{Yuezhang Peng}$^{1,*,\dagger}$, \textbf{Hao-Xiang Xu}$^{1,2,*}$, \textbf{Yuxin Liu}$^{3}$, \textbf{Yunchong Xiao}$^{1}$,
\textbf{Jiajun He}$^{1}$, \textbf{Wupeng Wang}$^{1}$, \textbf{Peixin Chen}$^{1}$,
\textbf{Zhifu Gao}$^{1}$, \textbf{Xie Chen}$^{3}$, \textbf{Xiangang Li}$^{1}$\\
$^{1}$Alibaba Token Hub, Alibaba Group, $^{2}$University of Science and Technology of China, $^{3}$Shanghai Jiao Tong University\\
{\hypersetup{hidelinks}%
\mbox{\href{https://github.com/QwenAudio/FunResearch/tree/main/Search-ASR}{\raisebox{-0.3em}{\includegraphics[height=1.5em]{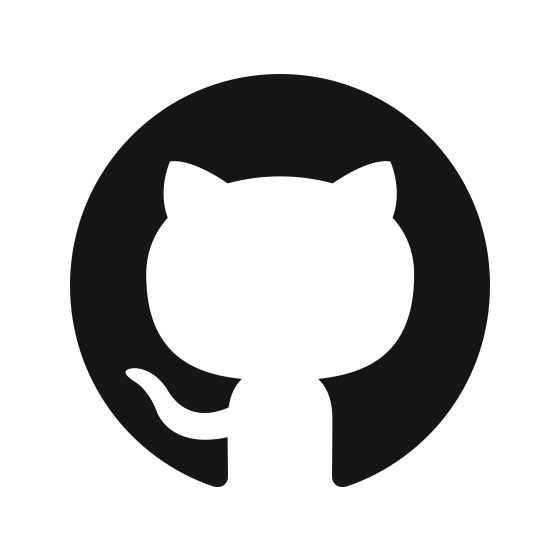}}\hspace{0.25em}Search-ASR \textperiodcentered{} Code}\qquad
\href{https://huggingface.co/Gatsby1984/Search-ASR}{\raisebox{-0.3em}{\includegraphics[height=1.3em]{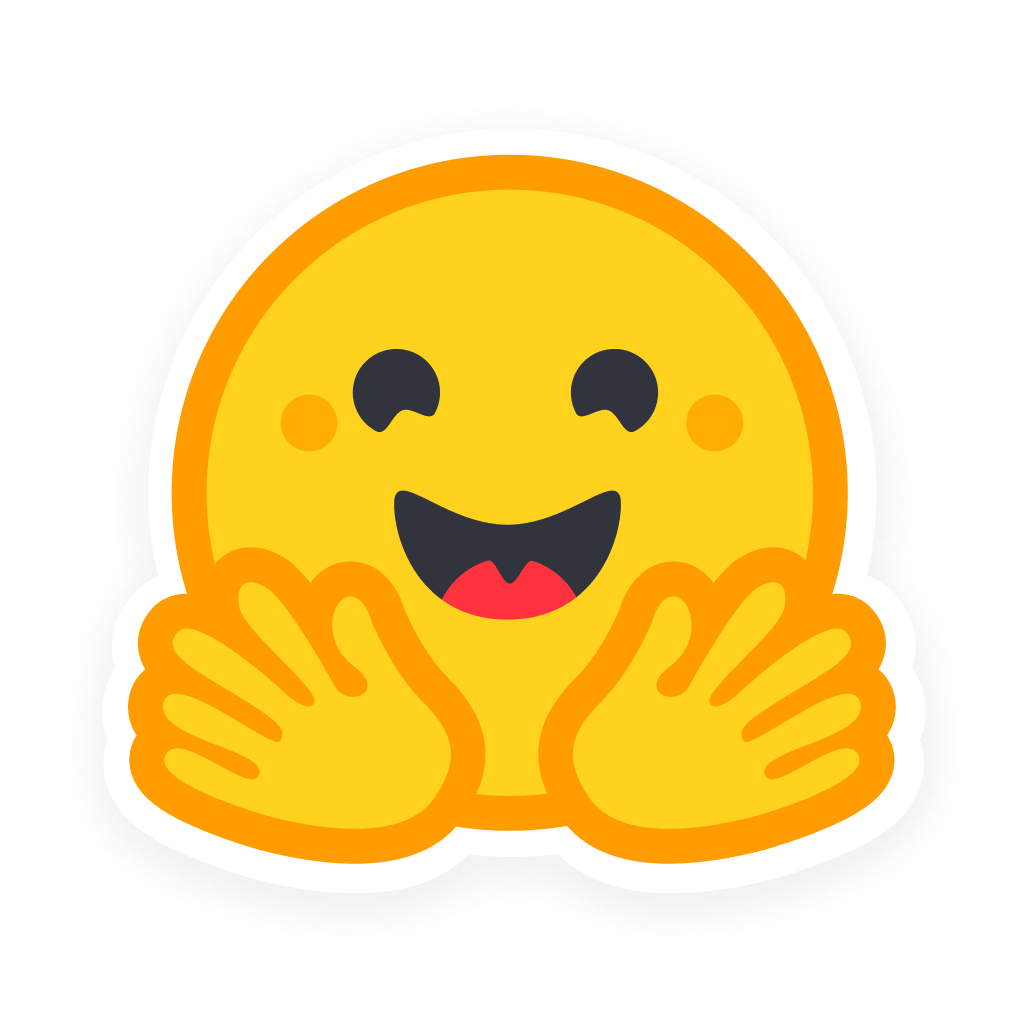}}\hspace{0.25em}Search-ASR \textperiodcentered{} Models}}}
}
}

\iclrfinalcopy 
\begin{document}

\maketitle
\begingroup
\renewcommand{\thefootnote}{\fnsymbol{footnote}}
\footnotetext[1]{Equal contribution.\quad $^{\dagger}$Corresponding author.}
\endgroup

\begin{abstract}
Large language models have advanced automatic speech recognition (ASR), improving multilingual and dialectal recognition and contextual understanding. However, despite accurately transcribing most of an utterance, ASR systems still struggle with emerging and long-tail entities owing to static parametric knowledge and limited coverage of prebuilt hotword retrieval resources. This paper introduces Search-Augmented Agentic ASR (Search-ASR), which trains speech agents to autonomously query Web search engines using acoustic cues and utterance context, retrieve candidate names and semantic information, and combine this evidence with the audio to produce transcriptions. We further develop a multi-stage post-training framework and a multi-agent data synthesis system that establish search capabilities through supervised finetuning and reinforcement learning while reducing redundant searches and unnecessary rewriting. Experiments on English and Chinese entity-focused ASR benchmarks
show that Search-ASR outperforms all evaluated open-source
baselines and remains competitive with evaluated closed-source
systems. Compared with its initialization model, Qwen3-Omni, Search-ASR reduces English word error rate and Chinese character error rate by 53.1\% and
25.5\%, while improving entity recall
in both languages.
\end{abstract}

\section{Introduction}

Large language models (LLMs) are expanding the capabilities of automatic speech recognition (ASR). By integrating acoustic modeling with language knowledge, recent LLM-based ASR models have advanced multilingual and dialectal recognition while enabling richer contextual understanding of spoken language \citep{an2025fun,chu2024qwen2,shi2026qwen3,xu2025qwen3}.

Nevertheless, even when an ASR system correctly transcribes most of an utterance, it may still misrecognize a newly released product, an uncommon personal name, or a specialized term \citep{li2024cb}. For example, on a speech sample containing ``Qwen 3.8 Max”, all seven evaluated open-source ASR or large audio-language models (LALMs) misrecognized the entity, producing variants such as ``Qun” or ``Quinn”. These entities often occupy only a small portion of an utterance but convey essential referential information. This raises a central question: Why do ASR models with extensive language knowledge still struggle to recognize emerging and long-tail entities? We examine this question from three perspectives.

First, \textbf{pronunciation and utterance-level context may not uniquely determine an entity's correct spelling.} For phonetically similar names, context can narrow the candidate set but may lack the entity knowledge needed for disambiguation, resulting in phonetically plausible yet referentially incorrect transcriptions \citep{gong2025br}. Second, \textbf{the entity knowledge required for disambiguation is not fully captured in model parameters.} New entities continually emerge, while long-tail entities are underrepresented in training, making these names difficult to recognize from parametric knowledge alone \citep{huber2026recognize}. Finally, \textbf{hotword retrieval helps address this limitation but remains constrained by vocabulary coverage and the richness of retrieved evidence.} Contextual biasing provides external candidates \citep{pundak2018deep}, but prebuilt vocabularies may not keep pace with emerging entities, and candidate names alone may be insufficient for semantic disambiguation. Models therefore need on-demand access to candidate entities and knowledge relevant to the current utterance.

\begin{figure}[t]
    \centering
    \setlength{\abovecaptionskip}{3pt}
    \includegraphics[width=0.9\linewidth]
{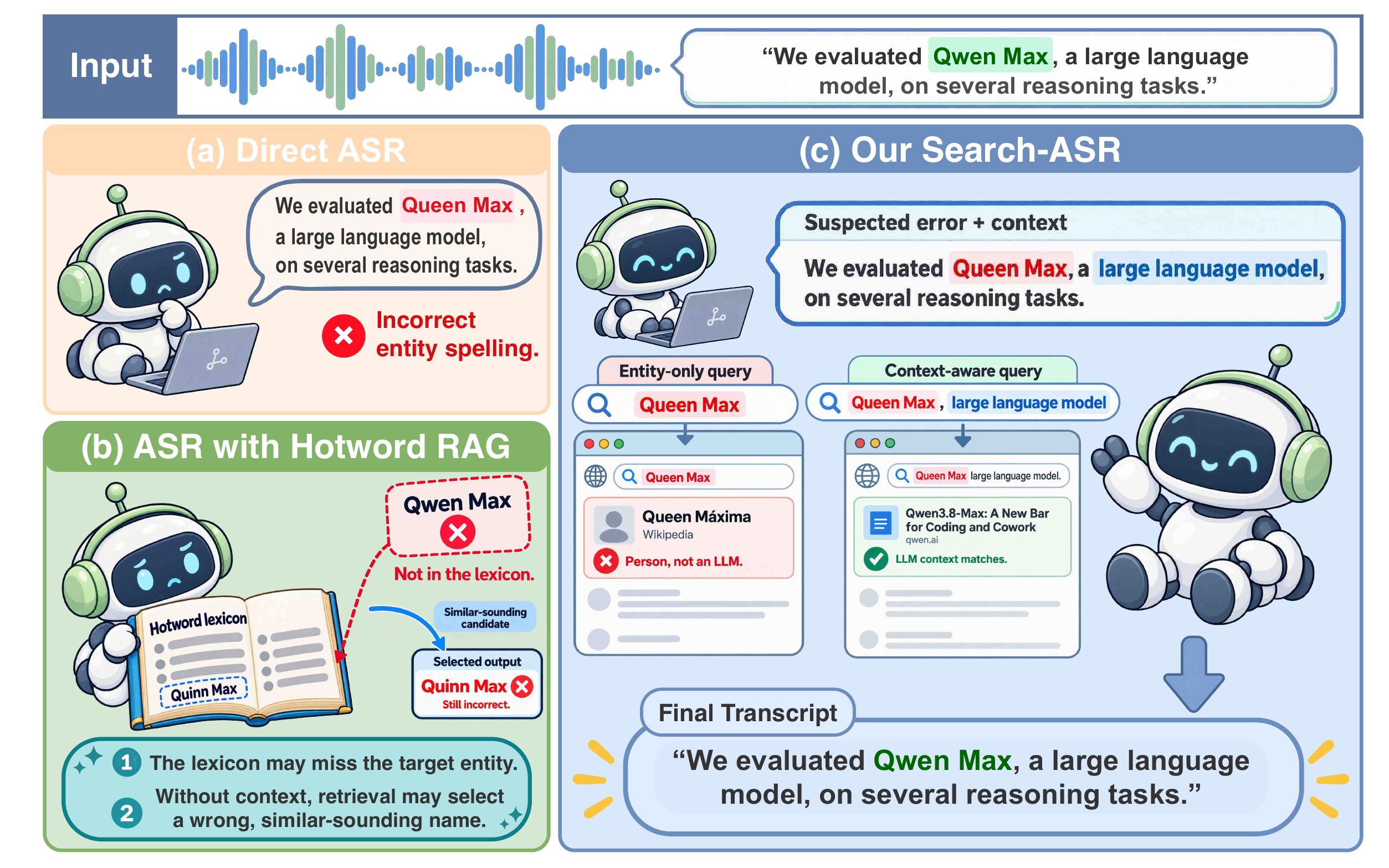}
    \caption{
        Entity recognition with three ASR approaches.
        (a) Direct ASR misspells the entity.
        (b) Hotword retrieval is limited by vocabulary coverage
        and semantic context.
        (c) Our Search-ASR uses Web evidence to correct the entity
        while preserving the remaining transcript.
    }
    \label{fig:inference_comparison}
    \vspace{-10pt}
\end{figure}

Motivated by this analysis, we introduce \textbf{Search-Augmented Agentic ASR (Search-ASR)}, which enables speech agents to autonomously invoke Web search based on acoustic cues and utterance context. Search-ASR retrieves candidate names and semantic information beyond prebuilt vocabularies from the public Internet, supplements parametric knowledge, and combines retrieved evidence with the audio to resolve entity ambiguity. Figure~\ref{fig:inference_comparison} compares the inference processes of direct ASR, hotword-retrieval-augmented ASR, and Search-ASR. However, search results can also induce additions and rewrites that are unsupported by the original speech. To teach agents when to search, how to use evidence, and how
to preserve transcription fidelity, we post-train Qwen3-Omni \citep{xu2025qwen3} using a multi-stage training framework and a multi-agent
data synthesis system. Through search-policy learning, rigorous data filtering, and faithfulness constraints, we jointly optimize search decisions and transcription quality. Our contributions are threefold:

\begin{itemize}[leftmargin=0pt, itemindent=0pt]
    \item \textbf{We introduce Search-ASR for entity-aware speech recognition.}
    Search-ASR incorporates Web search into the ASR Agent's decision-making process, using external candidate names and semantic information to address knowledge gaps in emerging and long-tail entity recognition.
    \item \textbf{We develop a multi-stage post-training and multi-agent data synthesis system.}
    Search-policy learning, rigorous trajectory filtering and general ASR data mixing jointly improve entity recognition and search behavior, while failure-trajectory-driven synthesis expands the set of training tasks.
    \item \textbf{We demonstrate improvements in entity recognition.}
    Search-ASR achieves leading English and Chinese entity recognition results among the evaluated open-source models and matches or exceeds the evaluated closed-source systems on selected metrics. Second-stage training further improves general ASR performance while reducing search frequency and generation overhead.
\end{itemize}

\section{Related Work}

\subsection{Automatic Speech Recognition}

Large-scale pretraining has advanced general ASR. Whisper~\citep{radford2023robust} improves robustness through large-scale weak supervision, while audio-language models such as Qwen2-Audio~\citep{chu2024qwen2} unify transcription with broader audio understanding tasks. To improve recognition of rare words and named entities, contextual biasing methods incorporate external phrases or vocabularies: CLAS~\citep{pundak2018deep} jointly models speech and contextual phrases, and TCPGen~\citep{sun2021tree} integrates candidate words into decoding through a tree-constrained pointer generator. Retrieval-based approaches extend this context: BR-ASR~\citep{gong2025br} supports scalable candidate retrieval through speech--text contrastive learning, while document-based retrieval-augmented ASR~\citep{shen2025retrieval} supplies domain-relevant text at inference time. Another line of work introduces feedback and revision into speech recognition. Interactive ASR~\citep{wang2026interactive} refines transcriptions through multi-turn semantic feedback and evaluates semantic correctness using an LLM judge. AgenticASR~\citep{jiang2026agenticasr} adopts an ASR--Refiner architecture that incrementally revises transcripts, focusing on disfluencies, self-corrections, and written-form output. These approaches supplement model knowledge, but their coverage depends on the available retrieval resources or humans' feedback.

\subsection{Tool Use and Agentic Reinforcement Learning}

LLM agents extend generation into a decision process involving reasoning, tool calls, and environmental feedback. ReAct~\citep{yao2022react} interleaves reasoning with actions, while Toolformer~\citep{schick2023toolformer} learns when and how to invoke tools through self-supervised data construction. AgentTuning~\citep{zeng2024agenttuning} mixes agent trajectories with general instruction data to develop tool-use capabilities while retaining general competence. Reinforcement learning (RL) further enables autonomous search: Search-R1~\citep{jin2025search} and R1-Searcher~\citep{song2025r1} optimize retrieval through outcome rewards, while DeepResearcher~\citep{zheng2025deepresearcher} trains agents in real Web environments. Tool use has also expanded to audio-language models. Spoken Function Calling~\citep{peng2026spoken} maps spoken instructions to structured function calls. Step-Audio 2~\citep{wu2025step} integrates external tools into end-to-end speech conversation. Stream RAG~\citep{arora2025stream} learns to issue tool queries during incoming speech and incorporate retrieved evidence into spoken responses. While these systems use external knowledge to support speech conversation, Search-ASR focuses on resolving entity ambiguity while preserving transcription fidelity.

\section{Methods}
\label{sec:methods}

\subsection{Problem Formulation and Search-ASR Inference}
\label{sec:formulation}

Given an audio input $x$, ASR aims to produce its corresponding transcription $y$. Without external context, recognition is modeled as $p_\theta(y \mid x)$, where $\theta$ denotes the model parameters. Retrieval-augmented ASR additionally retrieves audio-relevant context from an external knowledge base $\mathcal{B}$:
\begin{equation}
\begin{aligned}
c_x &= \mathcal{R}_\phi(x; \mathcal{B}), &p_{\theta,\phi}(y \mid x, \mathcal{B}) = p_\theta(y \mid x, c_x).
\end{aligned}
\end{equation}
Here, $\mathcal{R}_\phi$ is a retrieval procedure parameterized or configured by $\phi$, and $c_x$ contains retrieved candidate terms or relevant text. Retrieval may operate directly on acoustic features or use a preliminary transcription to construct queries. Thus, the context supplied to the recognition model varies with the input audio.

Search-ASR places search timing, query construction, and termination under a learned agent policy, allowing search decisions to adapt to previous interactions. Let $\pi_\theta$ denote the agent policy and $h_t$ the complete history before decision step $t$, including task instructions, the input audio, previous tool interactions, and prior reasoning. At each step, the agent selects an action $a_t$:
\begin{equation}
\begin{aligned}
a_t &\sim \pi_\theta(\cdot \mid h_t), &a_t \in \{(m,q): m \in \mathcal{T}\} \cup \{\operatorname{finish}(y)\}.
\end{aligned}
\end{equation}

where $\mathcal{T}$ contains Web search and an optional hotword
retrieval tool. A search action returns an observation $o_t$ from
the tool environment, which is appended to the history, whereas
$\operatorname{finish}(y)$ outputs the transcription and terminates
inference. When no search action is invoked, Search-ASR reduces to
direct transcription. As shown in Figure~\ref{fig:framework}(a),
the agent determines when and what to search, while the execution
layer manages search budgets and caching. Retrieved evidence supports
entity disambiguation, but the final transcription must remain
faithful to the audio.



\subsection{Multi-Stage Agentic Post-training}
\label{sec:posttraining}

\begin{figure}[t]
    \centering
    \setlength{\abovecaptionskip}{3pt}
    \includegraphics[width=\linewidth]{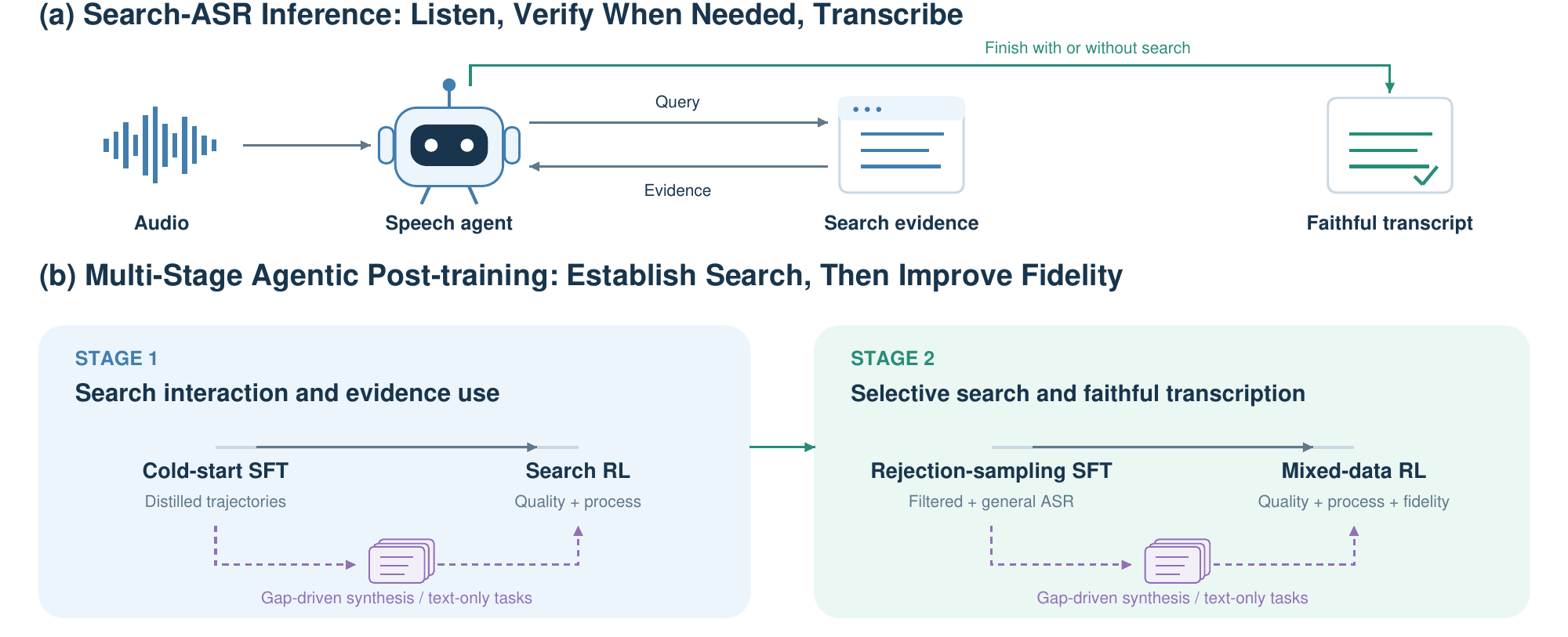}
    \caption{
        Overview of Search-ASR.
        (a) The agent either transcribes directly or searches for
        entity knowledge and transcribes.
        (b) Cold-start SFT and search RL establish tool-use capabilities,
        while rejection-sampling SFT and mixed-data RL improve
        transcription faithfulness.
    }
    \label{fig:framework}
    \vspace{-5pt}
\end{figure}

Starting from Qwen3-Omni \citep{xu2025qwen3}, we apply four post-training steps: cold-start SFT, search RL,
rejection-sampling SFT, and mixed-data RL
(Figure~\ref{fig:framework}(b)). Before each RL round, the preceding
SFT model is used to identify capability gaps and construct additional
training tasks through Section~\ref{sec:data_synthesis}.

\paragraph{Cold-start SFT.}
We first train on search-augmented ASR trajectories distilled from
Qwen3.7-Max~\citep{qwen37}. Let $\mathcal{D}$ be the training set and
$z=(z_1,\ldots,z_L)$ a trajectory containing instructions, model
outputs, and tool responses. Both SFT rounds optimize
\begin{equation}
\label{eq:sft_objective}
\mathcal{L}_{\mathrm{SFT}}(\theta)
=
-\mathbb{E}_{(x,z)\sim\mathcal{D}}
\left[
\frac{\sum_{i=1}^{L}m_i
\log\pi_\theta(z_i\mid x,z_{<i})}
{\sum_{i=1}^{L}m_i}
\right],
\end{equation}
where $m_i=1$ for assistant-generated reasoning, tool calls, and
final transcriptions, and $m_i=0$ for instructions, user inputs,
and tool responses. Masked tokens remain available as context.

\paragraph{Search RL.}
Starting from the cold-start model, we sample multiple trajectories
for each training input and optimize them with GRPO
\citep{shao2024deepseekmath}. Both RL rounds optimize only
assistant-generated tokens, while retaining tool responses as
context. The first-round reward is
\begin{equation}
R_1(\tau,y,y^\ast)
=
A(y,y^\ast)
-\lambda_{\mathrm{proc}}^{(1)}
C_{\mathrm{proc}}(\tau,y),
\end{equation}
where $A$ is the LLM-judged transcription score and
$C_{\mathrm{proc}}$ penalizes formatting and tool-interaction
violations. Search frequency is not directly rewarded; the model
must learn search decisions from their effect on transcription
quality.

\paragraph{Rejection-sampling SFT.}
To reduce search-induced additions, omissions, and rewriting, we
perform rejection sampling on entity-focused and general ASR data
using transcription scores, normalized CER, and interaction validity.
The retained trajectories are trained using ~\eqref{eq:sft_objective}, combining effective search corrections
with direct-transcription examples.

\paragraph{Mixed-data RL.}
Finally, we mix capability-boundary tasks synthesized in
Section~\ref{sec:data_synthesis} with general ASR data and continue
GRPO training using
\begin{equation}
\begin{aligned}
R_2(\tau,y,y^\ast)
={}&A(y,y^\ast)
-\lambda_{\mathrm{proc}}^{(2)}C_{\mathrm{proc}}(\tau,y)
-\lambda_{\mathrm{ac}}C_{\mathrm{ac}}(\tau,y,y^\ast)
-\lambda_{\mathrm{edit}}C_{\mathrm{edit}}(y,y^\ast).
\end{aligned}
\end{equation}
Here, $C_{\mathrm{ac}}$ uses an LLM judge to flag substitutions or
additions that appear to be driven by retrieved evidence; it is a
text-based proxy rather than a direct acoustic measurement.
$C_{\mathrm{edit}}$ penalizes normalized insertions, deletions, and
substitutions. Together, these terms encourage evidence-based entity
correction while discouraging unsupported changes.

\begin{figure}[t]
    \vspace{-8pt}
    \centering
    \setlength{\abovecaptionskip}{3pt}
    \includegraphics[width=\linewidth]{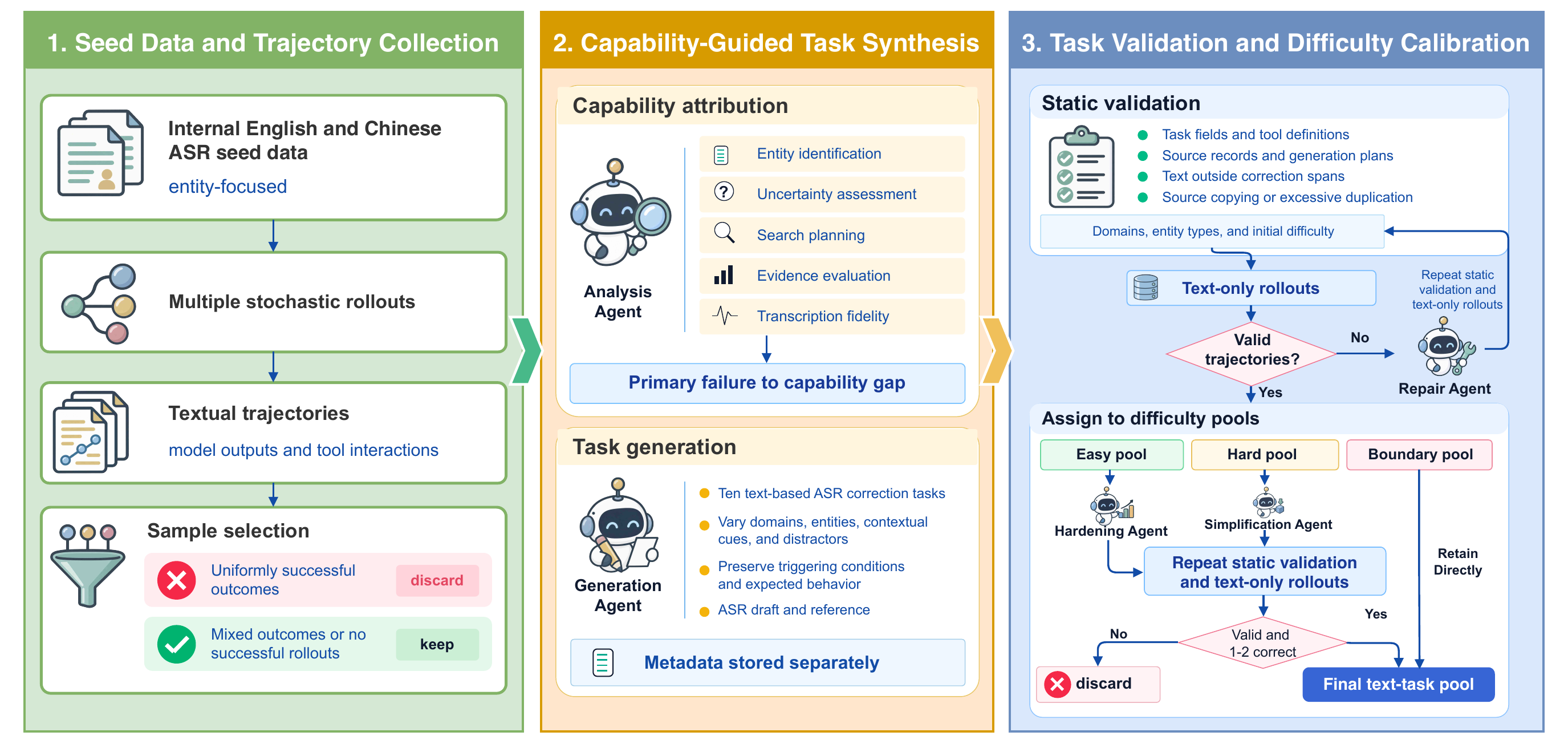}
\caption{
Multi-agent data synthesis for Search-ASR. Seed data and trajectory collection selects imperfectly
solved samples. Capability-guided task synthesis identifies capability
gaps and generates targeted text-based ASR tasks. Task validation and difficulty calibration validates,
repairs, and adjusts tasks to retain capability-boundary
examples for RL.
}
    \label{syn}
    \vspace{-5pt}
\end{figure}

\subsection{Multi-Agent Data Synthesis}
\label{sec:data_synthesis}


As illustrated in Figure~\ref{syn}, we synthesize text-based ASR correction tasks from capability gaps identified in seed trajectories,
then validate and calibrate them for subsequent RL.
All synthesis agents use Qwen3.7-Max~\citep{qwen37}, with role-specific
prompts provided in Appendix~\ref{app:agent-prompts}.

\subsubsection{Seed Data and Trajectory Collection}

We use internal English and Chinese entity-focused ASR data as seeds. Before each RL stage, we collect eight stochastic rollouts for
each seed utterance using the preceding SFT model, following the inference procedure in Section~\ref{sec:formulation}. We record model outputs and tool interactions as textual
trajectories and determine whether each rollout succeeds by comparing its final transcription with the reference transcription. 
We retain samples with at least one failed rollout, preserving all their trajectories and reference transcriptions for capability attribution and task generation.

\subsubsection{Capability-Guided Task Synthesis}

\paragraph{Capability attribution.}

We examine failures in five areas that span candidate formation through final transcription: entity identification, uncertainty assessment, search planning, evidence evaluation, and transcription fidelity. For each sample, the \textit{Analysis Agent} compares failed trajectories with reliable successful ones when available. Without a reliable successful trajectory, it constructs an auxiliary reference from the reference transcription and existing interaction evidence, without inventing tool responses or unsupported reasoning steps. This reference supports attribution only and is not an observed successful rollout.

For each failed trajectory, the agent identifies the earliest evidence-supported primary failure and assigns it to one of five capability categories. It provides an open-ended description of the specific failure mechanism, grounding the triggers, erroneous decisions, consequences, and expected behavior in model outputs, queries, and tool responses. Within each sample, failures are grouped into a capability gap only when they share both the capability category and the specific failure mechanism. Samples with insufficient attribution evidence or problematic tasks are excluded. Each retained sample yields one or more evidence-supported gaps,
one designated as primary, each linked to its source sample and
supporting trajectories and used as a separate task-generation target.


\paragraph{Task generation.}
For each capability gap, the \textit{Generation Agent} plans and generates ten text-based ASR correction tasks using the seed and attribution evidence. Tasks preserve the gap's failure mechanism, triggering conditions, and expected behavior while varying domains, entities, contextual cues, and distractors. Each generation plan covers at least five domains and three entity types, with varied initial difficulty. Tasks exclude central seed entities and distinctive expressions while retaining links to their source sample and gap.
Each task pairs an ASR draft with a reference transcription that corrects only local errors supported by context, phonetic or orthographic cues, and verifiable entity information, leaving other content unchanged. Tasks targeting transcription fidelity include protected spans outside the correction spans, preserved verbatim in both the draft and reference. During RL, the model receives the draft and tool interface and generates its own
trajectories. The reference is used only for reward computation. Capability labels, attribution evidence, and generation rationales are stored as metadata and excluded from model inputs.

\subsubsection{Task Validation and Difficulty Calibration}

\paragraph{Static validation.}
We systematically check generated tasks in four key areas: completeness of task fields and tool definitions, consistency of source identifiers
and task metadata with source records and generation plans, verbatim agreement between the draft and reference outside correction spans, and avoidance of prohibited source reuse or excessive duplication within each task set. Coverage of domains, entity types, and initial difficulty is checked separately for each generated task set before final filtering. Tasks failing individual checks are discarded.

\paragraph{Rollout-based calibration.}
We use mixed rollout outcomes as an empirical indicator of tasks near the model's capability boundary, aiming to provide within-group reward differences for RL. 
Each task receives three text-only rollouts from the fixed SFT model used for seed collection. Valid trajectories must terminate normally, yield parseable answers, and have matched tool calls and responses. Incorrect answers alone do not invalidate trajectories. 
For tasks lacking three valid trajectories, the \textit{Repair Agent} examines execution records and attempts at most one repair of
identifiable task or interface defects, such as conflicting instructions or incorrect interface bindings, while preserving task intent and target capability. Repaired tasks repeat static
checks and, if they pass, receive three fresh rollouts. Tasks that fail static checks or still lack three valid trajectories are discarded.

Each task with three valid trajectories enters the easy pool if all three answers are correct, the boundary pool if one or two are correct, and the hard pool if none are correct. Boundary tasks are retained directly.
For easy tasks, the \textit{Hardening Agent} uses successful trajectories to remove redundant hints, strengthen distractors, or increase evidence-comparison demands. For hard tasks, the \textit{Simplification Agent} uses failed trajectories to add contextual cues, reduce ambiguity, or remove verification steps unrelated to the target gap. Both preserve the target gap and sufficient evidence for the reference without revealing the answer. After at most one difficulty adjustment, easy and hard tasks undergo static checks and, if passed, three fresh rollouts, joining the retained boundary tasks in the final text-task pool only if all three trajectories are valid and one or two answers are correct. All other adjusted tasks are discarded without further repair or adjustment. Details are provided in Appendix~\ref{app:case-studies}.

\section{Experiments}
\label{sec:experiments}

We build Search-ASR on Qwen3-Omni through multi-stage SFT and RL using 8 NVIDIA H100 GPUs.
Training uses both Web search via Google Serper and internal hotword retrieval,
whereas evaluation uses Web search as the only source of external
retrieval evidence. We construct English and Chinese entity-focused
ASR benchmarks, primarily covering AI-related entities introduced
after June 2026, and additionally evaluate general ASR performance on Common Voice 15 \citep{ardila2020common} English (CV15-en) and
Chinese (CV15-cn), LibriSpeech test-other (LS test-other)\citep{panayotov2015librispeech}, and WenetSpeech test-net (WS test-net) \citep{zhang2022wenetspeech}.

We report word error rate (WER) for English, character error
rate (CER) for Chinese, and entity recall. To assess semantic correctness and entity spelling before normalization, we also report the mean LLM Judge Score with Qwen3.6-Plus \citep{qwen36plus}. Full training and inference configurations, dataset construction details and statistics, and evaluation protocols are in Appendix \ref{app:experimental_details}.


\subsection{Entity-Aware ASR Results}
\label{sec:entity_results}

\begin{table}[t!]
    \centering
    \caption{
        Results on the English and Chinese entity-focused ASR
        benchmarks. English WER, Chinese CER, and entity recall
        are reported as percentages. Judge denotes the mean
        LLM Judge Score.
        \textbf{Bold} and \underline{underlining} indicate the best and second-best
        distinct values in each column.
    }
    \label{tab:entity_results}
    \small
    \setlength{\tabcolsep}{4pt}
    \resizebox{\linewidth}{!}{%
    \begin{tabular}{lrrrrrr}
        \toprule
        & \multicolumn{3}{c}{English}
        & \multicolumn{3}{c}{Chinese} \\
        \cmidrule(lr){2-4}
        \cmidrule(lr){5-7}
        Model
        & WER $\downarrow$
        & Recall $\uparrow$
        & Judge $\uparrow$
        & CER $\downarrow$
        & Recall $\uparrow$
        & Judge $\uparrow$ \\
        \midrule
        \multicolumn{7}{l}{\textit{Open-source models}} \\
        Qwen3-Omni \citep{xu2025qwen3}
        & 4.58 & 63.86 & 0.57
        & 4.91 & 43.54 & 0.36 \\
        Qwen3-ASR-1.7B \citep{shi2026qwen3}
        & 3.12 & 74.10 & 0.60
        & 5.52 & 40.76 & 0.33 \\
        Whisper-large-v3 \citep{radford2023robust}
        & 3.23 & 75.50 & 0.59
        & 10.91 & 43.04 & 0.14 \\
        Kimi-Audio-Instruct \citep{ding2025kimi}
        & 3.68 & 61.65 & 0.40
        & 6.47 & 31.14 & 0.25 \\
        Step-Audio2-mini \citep{wu2025step}
        & 4.20 & 70.48 & 0.50
        & 6.60 & 32.66 & 0.25 \\
        VibeVoice-ASR-7B \citep{peng2026vibevoice}
        & 3.52 & 69.08 & 0.54
        & 17.14 & 34.18 & 0.15 \\
        FireRedAudio \citep{shen2026fireredaudio}
        & 4.89 & 61.24 & 0.42
        & 6.10 & 34.68 & 0.26 \\
        \midrule
        \multicolumn{7}{l}{\textit{Closed-source systems}\tablefootnote{All closed-source model results were obtained in September 2026.}} \\
        Gemini 3.1 Pro Preview
        & 3.62 & 77.11 & 0.57
        & 9.85 & 49.37 & 0.30 \\
        Azure MAI Transcribe 1
        & 3.09 & 76.51 & 0.61
        & 3.80 & 62.03 & 0.42 \\
        GPT-4o Transcribe \citep{hurst2024gpt}
        & 2.72 & 75.90 & 0.63
        & 10.24 & 37.72 & 0.21 \\
        Qwen3.5-Omni-Plus \citep{team2026qwen3}
        & \underline{2.24} & \textbf{82.13} & \textbf{0.71}
        & 4.80 & 61.77 & \underline{0.52} \\
        Qwen-Audio-3.0-Flash \citep{bian2026qwen}
        & 2.56 & 79.92 & 0.65
        & \textbf{3.34} & \textbf{66.84} & \textbf{0.55} \\
        Seed ASR \citep{bai2024seed}
        & 3.82 & 78.51 & 0.53
        & 5.03 & 51.39 & 0.40 \\
        \midrule
        Search-ASR (Ours)
        & \textbf{2.15} & \underline{80.12} & \underline{0.70}
        & \underline{3.66} & \underline{64.81} & \textbf{0.55} \\
        \bottomrule
    \end{tabular}%
    }
    \vspace{-5pt}
\end{table}

\begin{figure*}[t]
    \centering
    \setlength{\abovecaptionskip}{3pt}
    \includegraphics[width=\textwidth]
    {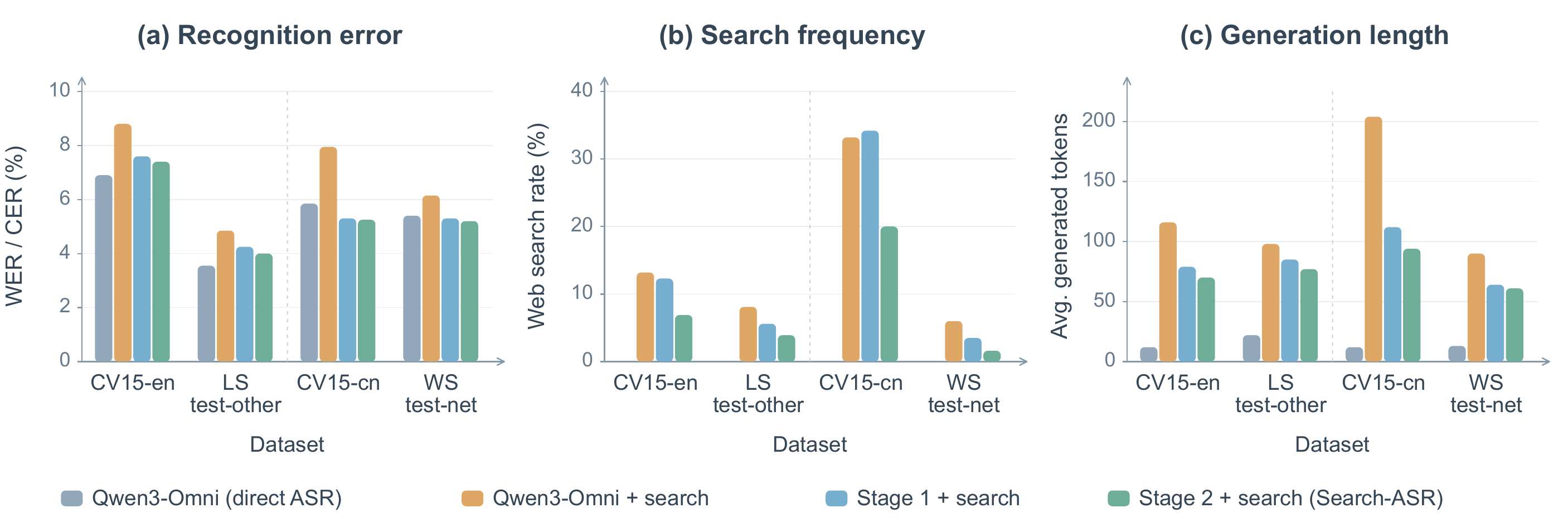}
    \vspace{-3mm}
\caption{
    General ASR accuracy and inference overhead.
    (a) English WER and Chinese CER.
    (b) Web search rate.
    (c) Average generated token count.
    Qwen3-Omni is evaluated with and without search;
    both post-training stages use search-enabled inference.
}
    \label{fig:general_results}
    \vspace{-10pt}
\end{figure*}



\paragraph{Search-ASR outperforms the evaluated open-source models
and is competitive with closed-source systems.}
As shown in Table~\ref{tab:entity_results}, Search-ASR outperforms
all evaluated open-source baselines across all six metrics.
Compared with Qwen3-Omni, English WER decreases from 4.58\%
to 2.15\%, and Chinese CER decreases from 4.91\% to 3.66\%.
Across all evaluated systems, Search-ASR achieves the lowest
English WER, ranks second in English entity recall and Judge
Score, and ties for the best Chinese Judge Score.
Qwen3.5-Omni-Plus retains higher English recall and Judge Score,
while Qwen-Audio-3.0-Flash achieves lower Chinese CER and
higher entity recall.

\paragraph{Entity recall and Judge Score complement overall error rates.}
Lower WER does not necessarily imply better entity recognition.
For example, Qwen3-ASR-1.7B achieves lower English WER than
Whisper-large-v3 but lower entity recall. Search-ASR likewise achieves lower
English WER than Qwen3.5-Omni-Plus but
a slightly lower Judge Score.
Entity recall measures target-name recovery, while Judge Score
assesses semantic correctness and writing conventions,
complementing overall transcription error rates.

\subsection{General ASR Results}
\label{sec:general_results}


\paragraph{Post-training improves search-enabled recognition
and efficiency, but some costs remain.}
As shown in Figure~\ref{fig:general_results}, the search-enabled
Qwen3-Omni baseline has higher error rates and longer outputs
than direct ASR on all four benchmarks.
Post-training progressively improves recognition and reduces
generation length. Relative to the first-stage model,
second-stage training lowers error rates on all four benchmarks,
reduces Web search rates by 31.6\% to 54.3\%, and decreases
generated token counts by 5.2\% to 16.2\%.
Compared with direct Qwen3-Omni, Search-ASR reduces Chinese
CER by 0.63 and 0.25 percentage points on CV15-cn and
WenetSpeech test-net, respectively, but retains higher
English WER and longer outputs.
Thus, post-training improves the balance between recognition
accuracy and inference overhead without eliminating all
costs of search-enabled recognition.

\subsection{Training Dynamics}
\label{sec:training_dynamics}

\begin{wrapfigure}{r}{0.50\linewidth}
    \vspace{-20pt}
    \centering
    \includegraphics[width=\linewidth]
        {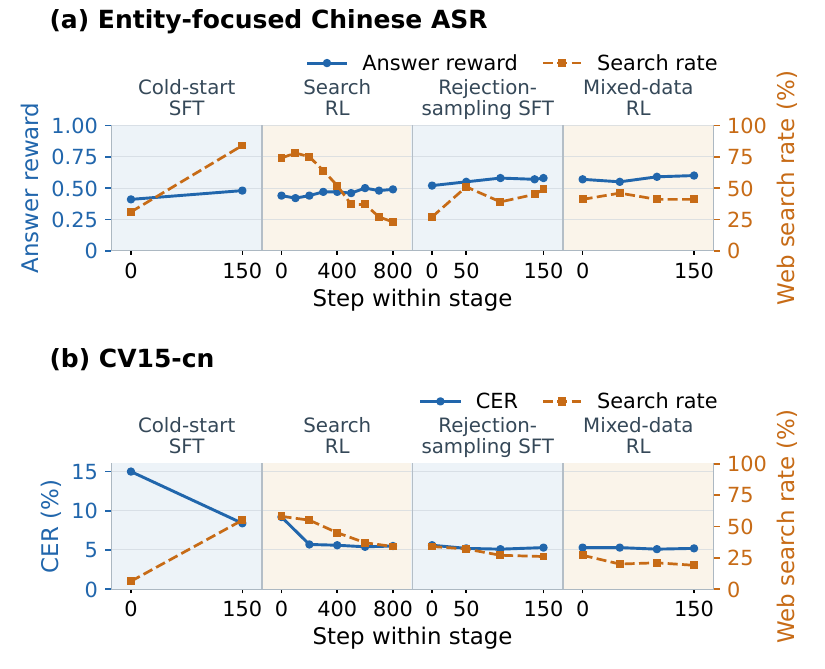}
    \caption{
        Recognition quality and Web search rate across
        post-training phases.
    }
    \label{fig:training_dynamics}
    \vspace{-15pt}
\end{wrapfigure}


\paragraph{Post-training improves recognition while refining search behavior.}
Figure~\ref{fig:training_dynamics} shows distinct changes
in recognition quality and search frequency across phases.
Cold-start SFT improves recognition while increasing search,
whereas Search RL further improves recognition with
substantially fewer searches.
Rejection-sampling SFT improves entity answer reward while
increasing search on the entity benchmark and reducing it
on CV15-cn.
Mixed-data RL further improves entity answer reward
without increasing the endpoint search rate and reduces
search on CV15-cn with little change in CER.
These within-phase trends suggest that post-training refines
when and how to search, rather than merely increasing retrieval.



\subsection{Ablation Study}
\label{sec:ablation}

\paragraph{Retrieved evidence and synthetic data improve entity recognition.}
As shown in Table~\ref{tab:ablation}, Web search and synthetic
data each improve all six metrics at both training stages.
To examine the contribution of retrieved evidence, we additionally
evaluate Search-ASR with the same search prompt but empty
responses from both retrieval tools. Restoring Web results
reduces English WER from 2.88\% to 2.15\% and Chinese CER
from 4.27\% to 3.66\%, while improving entity recall and
Judge Scores in both languages. Adding synthetic data
further improves both Judge Scores by 0.04, supporting
the complementary benefits of retrieved evidence and
capability-gap-driven training data.

\begin{table}[t!]
\centering
\caption{
Entity-focused ASR ablations.
Empty results uses the search prompt with empty RAG/Web responses;
w/o synth.\ excludes synthetic training data.
WER, CER, and recall are percentages.
Bold/underlined values indicate best/second-best results.
}
\label{tab:ablation}
\small
\setlength{\tabcolsep}{4pt}
\resizebox{\linewidth}{!}{%
\begin{tabular}{llrrrrrr}
\toprule
& & \multicolumn{3}{c}{English}
& \multicolumn{3}{c}{Chinese} \\
\cmidrule(lr){3-5}
\cmidrule(lr){6-8}
Model & Setting
& WER $\downarrow$
& Recall $\uparrow$
& Judge $\uparrow$
& CER $\downarrow$
& Recall $\uparrow$
& Judge $\uparrow$ \\
\midrule
\multirow{2}{*}{Qwen3-Omni}
& Direct ASR
& 4.58 & 63.86 & 0.57
& 4.91 & 43.54 & 0.36 \\
& Web search
& 11.43 & 66.27 & 0.54
& 29.95 & 45.82 & 0.35 \\
\midrule
\multirow{3}{*}{First-stage model}
& Direct ASR
& 3.52 & 64.66 & 0.55
& 4.68 & 51.14 & 0.44 \\
& Web search w/o synth.
& 3.04 & 72.09 & 0.59
& 4.15 & 61.77 & 0.52 \\
& Web search
& 2.83 & 73.90 & 0.60
& 4.03 & \underline{63.80} & \underline{0.54} \\
\midrule
\multirow{4}{*}{\shortstack[l]{Search-ASR\\(Second-stage model)}}
& Direct ASR
& 3.09 & 70.48 & 0.62
& 4.36 & 52.91 & 0.45 \\
& Web search (empty results)
& 2.88 & 73.49 & 0.63
& 4.27 & 56.96 & 0.49 \\
& Web search w/o synth.
& \underline{2.37} & \underline{76.91} & \underline{0.66}
& \underline{3.84} & 62.78 & 0.51 \\
& Web search
& \textbf{2.15} & \textbf{80.12} & \textbf{0.70}
& \textbf{3.66} & \textbf{64.81} & \textbf{0.55} \\
\bottomrule
\end{tabular}%
}
\vspace{-5pt}
\end{table}


\subsection{Search-ASR Behavior Analysis}
\label{sec:search_behavior}

\begin{figure*}[t]
    \centering
    \setlength{\abovecaptionskip}{3pt}
    \includegraphics[width=0.32\textwidth]
        {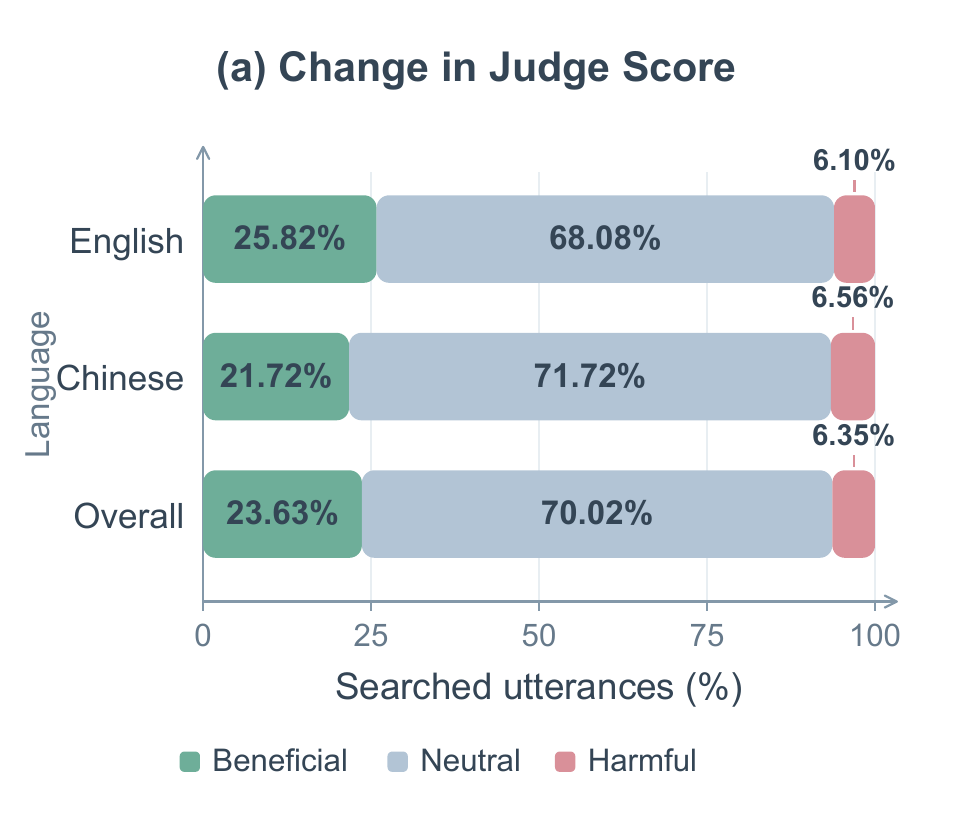}\hfill
    \includegraphics[width=0.32\textwidth]
        {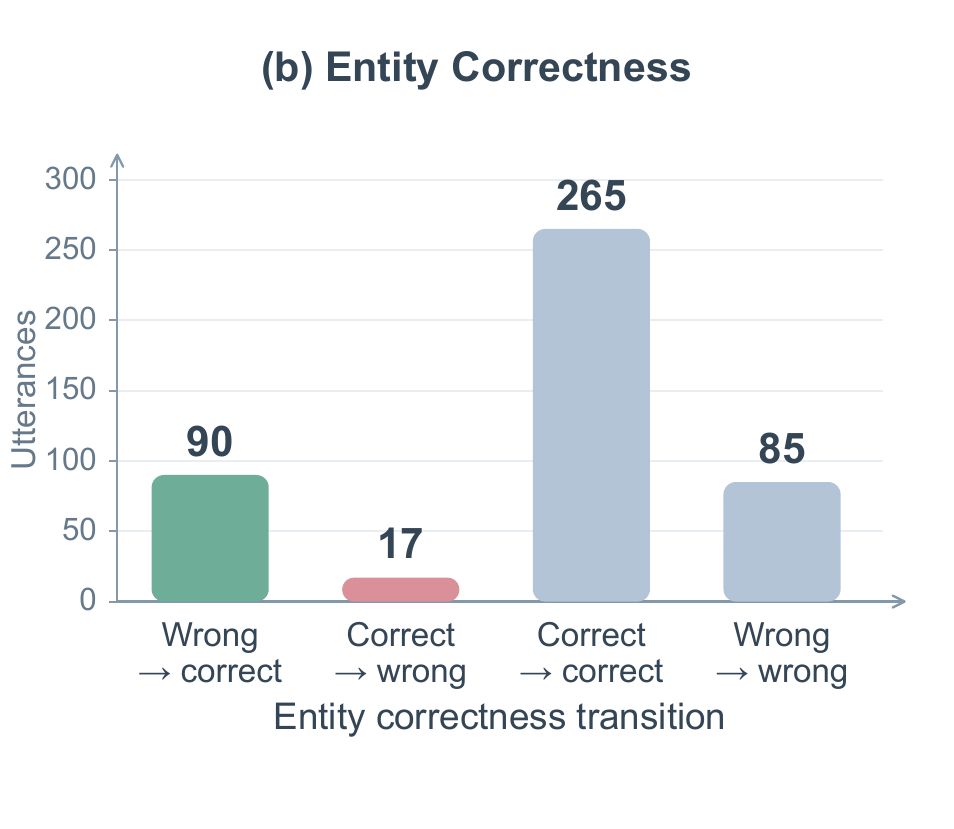}\hfill
    \includegraphics[width=0.32\textwidth]
{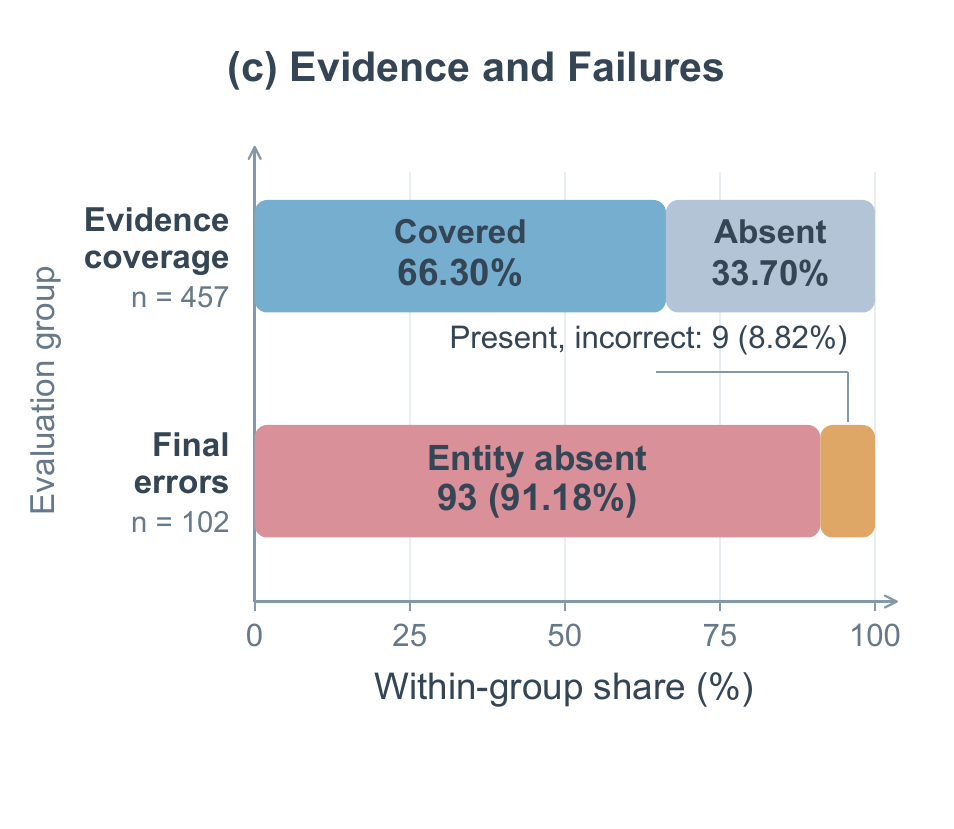}\hfill
\vspace{-3mm}
    \caption{
        Search behavior among 457 utterances that invoke Web search.
        (a) Judge Score changes relative to direct ASR.
        (b) Entity correctness transitions, yielding 73 net corrections.
        (c) Evidence coverage over searched utterances and failure
        breakdown over 102 incorrect final entities.
    }
    \label{fig:search_behavior}
    \vspace{-5pt}
\end{figure*}

\paragraph{Search yields net entity gains, while retrieval coverage remains a major limitation.}
Across 893 paired evaluations, Search-ASR invokes Web search on
457 utterances, averaging 1.07 Web calls per searched
utterance. As shown in Figure~\ref{fig:search_behavior}(a),
23.63\% of searched utterances receive higher judge scores than
direct ASR, whereas 6.35\% receive lower scores and 70.02\% remain
unchanged. At the entity level, the search-enabled setting corrects
90 initially incorrect predictions and introduces errors in 17
initially correct predictions, yielding a net gain of 73
recognized utterances, as illustrated in Figure~\ref{fig:search_behavior}(b). In Figure~\ref{fig:search_behavior}(c), retrieved evidence contains the target entity in 66.30\% of searched utterances; within this subset, final entity correctness reaches
97.03\%. Among the 102 searched utterances with incorrect final
entities, 91.18\% lack the target entity in the retrieved
evidence, while 8.82\% contain it but still produce an
incorrect entity.
These observations motivate improving query construction and
retrieval coverage while retaining safeguards against
search-induced errors. Because the direct and search-enabled
settings also use different prompts, these comparisons characterize
their observed behavior rather than isolate the causal effect of
tool access.

\vspace{-3mm}
\subsection{Comparison with Cascaded System}
\label{sec:cascade_comparison}


\noindent\textbf{Search-ASR achieves lower entity error rates
with less frequent search than the cascade.}
We compare Qwen3-Omni, its cascade with Qwen3.7-Max, and
Search-ASR in Table~\ref{tab:cascade_comparison}.
The cascade corrects ASR drafts using Web search without
audio or references. Relative to Qwen3-Omni, it improves
English entity WER, entity recall, and Judge Scores, but
increases Chinese entity CER and error rates on all four
general ASR benchmarks.
Search-ASR achieves lower error rates than the cascade
on five of six benchmarks, with CV15-en as the exception,
and the highest English entity recall; the cascade leads
in Chinese recall and both Judge Scores.
Search-ASR also searches less frequently on general ASR
benchmarks (7.90\% versus 43.22\%), although its WER on
both English general ASR benchmarks remains above the
base model's.

\begin{table*}[t]
    \centering
    \caption{
        Comparison with a cascaded system.
        English and Chinese recognition errors are reported
        as WER and CER, respectively.
        Error rates, entity recall, and search rate are percentages.
        Judge denotes the mean LLM Judge Score.
        Search rate is measured on general ASR benchmarks.
        \textbf{Bold} indicates the best recognition result.
    }
    \label{tab:cascade_comparison}
    \small
    \setlength{\tabcolsep}{3pt}
    \renewcommand{\arraystretch}{1.12}
    \resizebox{\textwidth}{!}{%
    \begin{tabular}{lccccccccccc}
        \toprule
        & \multicolumn{6}{c}{Entity-focused ASR}
        & \multicolumn{5}{c}{General ASR} \\
        \cmidrule(lr){2-7}
        \cmidrule(lr){8-12}
        & \multicolumn{3}{c}{English}
        & \multicolumn{3}{c}{Chinese}
        & \multicolumn{2}{c}{WER $\downarrow$}
        & \multicolumn{2}{c}{CER $\downarrow$}
        & Search rate \\
        \cmidrule(lr){2-4}
        \cmidrule(lr){5-7}
        \cmidrule(lr){8-9}
        \cmidrule(lr){10-11}
        Method
        & WER $\downarrow$
        & Recall $\uparrow$
        & Judge $\uparrow$
        & CER $\downarrow$
        & Recall $\uparrow$
        & Judge $\uparrow$
        & \shortstack{CV15-en}
        & \shortstack{LS\\test-other}
        & \shortstack{CV15-cn}
        & \shortstack{WS\\test-net}
        & \\
        \midrule
        Qwen3-Omni
        & 4.58 & 63.86 & 0.57
        & 4.91 & 43.54 & 0.36
        & \textbf{6.92} & \textbf{3.54} & 5.84 & 5.38
        & 0.00 \\
        Cascaded System
        & 2.83 & 79.52 & \textbf{0.74}
        & 6.11 & \textbf{66.58} & \textbf{0.56}
        & 7.16 & 4.56 & 5.86 & 5.86
        & 43.22 \\
        \midrule
        Search-ASR
        & \textbf{2.15} & \textbf{80.12} & 0.70
        & \textbf{3.66} & 64.81 & 0.55
        & 7.35 & 4.03 & \textbf{5.21} & \textbf{5.13}
        & 7.90 \\
        \bottomrule
    \end{tabular}%
    }
    \vspace{-10pt}
\end{table*}

\section{Conclusion}

We introduced Search-ASR, which incorporates on-demand Web search into the ASR model’s decision-making process to address knowledge gaps in emerging and long-tail entity recognition. By combining multi-stage post-training with multi-agent data synthesis, we jointly improve entity recognition and tool-use behavior. Experiments show that Search-ASR outperforms the evaluated open-source models on English and Chinese entity-focused benchmarks and matches or exceeds closed-source systems on selected metrics. Second-stage training further improves general ASR performance while reducing search calls and generation overhead. These findings highlight the potential of autonomously acquiring and faithfully using external knowledge for entity-aware speech recognition. Future work will improve search efficiency and the reliability of evidence utilization, and evaluate generalization across broader domains and real-world speech scenarios.

\newpage





\subsection*{AI Use Statement}

We used generative AI to assist with manuscript drafting and
language polishing. We also used Qwen3.7-Max to help generate
reference texts for the entity-focused benchmarks and
synthesized training tasks for reinforcement learning through
the multi-agent pipeline proposed in this work.
The data generation, filtering, and calibration procedures
are detailed in the methods section and appendix.
The authors reviewed and revised AI-assisted manuscript
content and performed quality checks on the
generated data following the procedures described in the paper.
We take responsibility for all final content of this work,
including text, claims, figures, and data produced with the
assistance of generative AI.

\subsection*{Reproducibility Statement}

To support reproducibility, Section~\ref{sec:methods}
describes Search-ASR's inference procedure, multi-stage
post-training, and data synthesis pipeline.
Appendix~\ref{app:data_synthesis} provides agent instructions,
synthetic data statistics, and examples.
Appendix~\ref{app:experimental_details} details benchmark
construction, training hyperparameters, reward configurations,
inference settings, evaluation rules, and associated prompts,
together with complete inference trajectories.
Code, trained Search-ASR model weights, and the English
and Chinese entity-focused benchmarks are publicly available
through our \href{https://github.com/QwenAudio/FunResearch/tree/main/Search-ASR}{GitHub}
and \href{https://huggingface.co/Gatsby1984/Search-ASR}{Hugging Face} repositories
to support independent evaluation and further research.

\bibliography{iclr2027_conference}
\bibliographystyle{iclr2027_conference}

\newpage

\appendix




\section{Details of Multi-Agent Data Synthesis}
\label{app:data_synthesis}

\subsection{Agent Harnesses}\label{app:agent-prompts}

\begin{figure*}[p]
    \centering
    \includegraphics[
        width=\linewidth,
        height=0.85\textheight,
        keepaspectratio
    ]{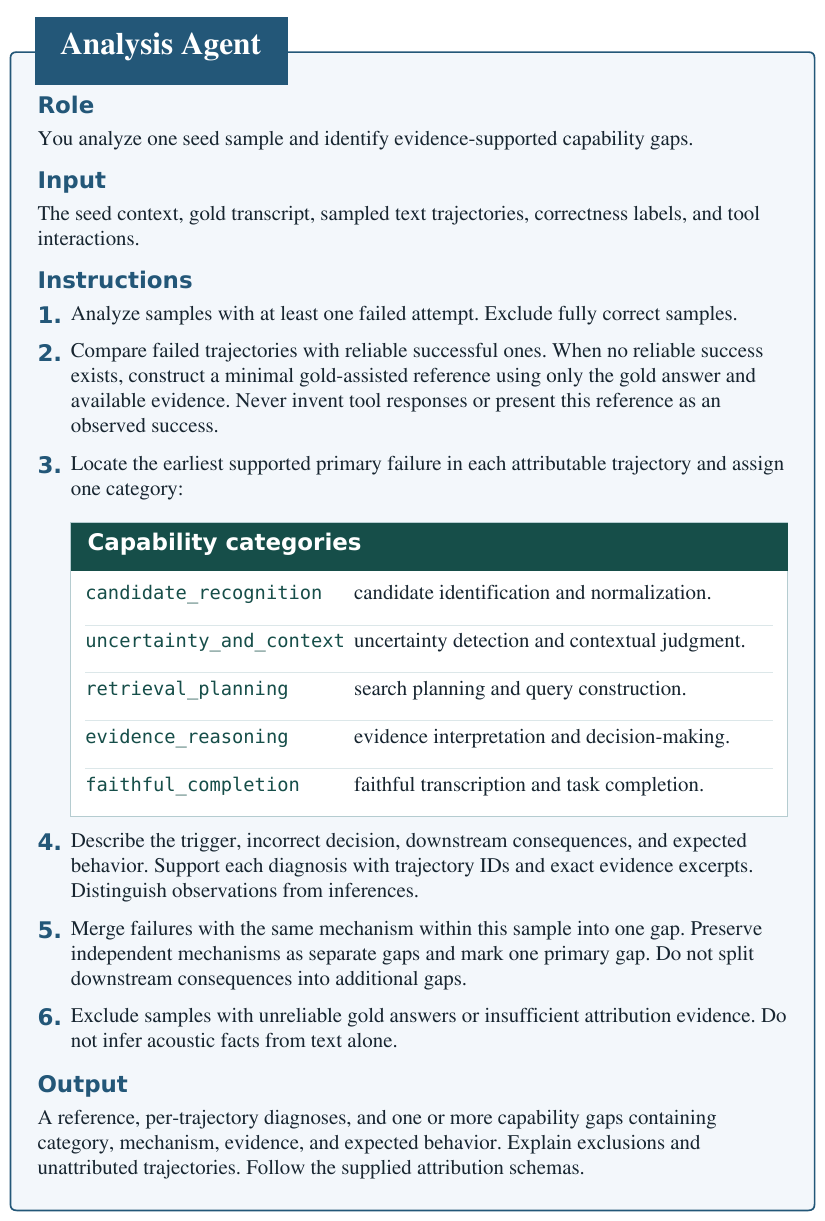}
    \caption{
        Harness instructions for the Analysis Agent.
    }
    \label{fig:analysis_agent_harness}
\end{figure*}

\begin{figure*}[p]
    \centering
    \includegraphics[
        width=\linewidth,
        height=0.85\textheight,
        keepaspectratio
    ]{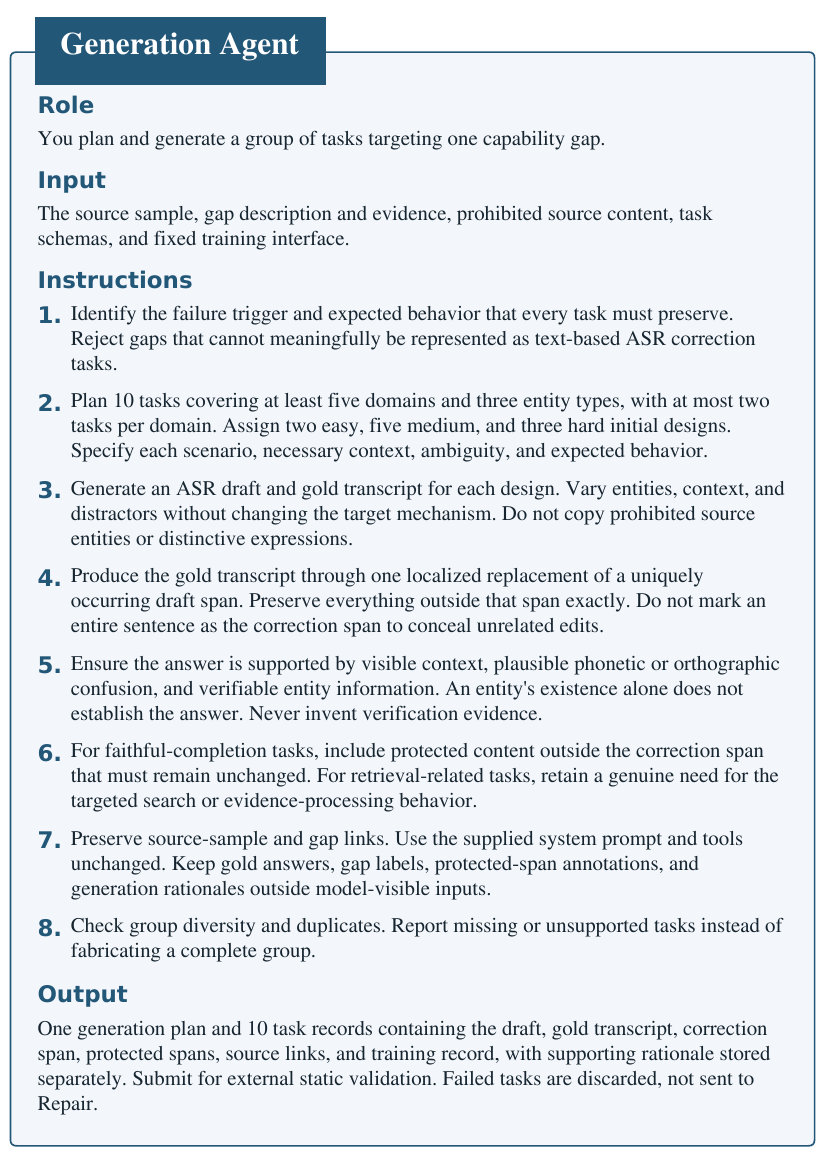}
    \caption{
        Harness instructions for the Generation Agent.
    }
    \label{fig:generation_agent_harness}
\end{figure*}

\begin{figure*}[p]
    \centering
    \includegraphics[
        width=\linewidth,
        height=0.85\textheight,
        keepaspectratio
    ]{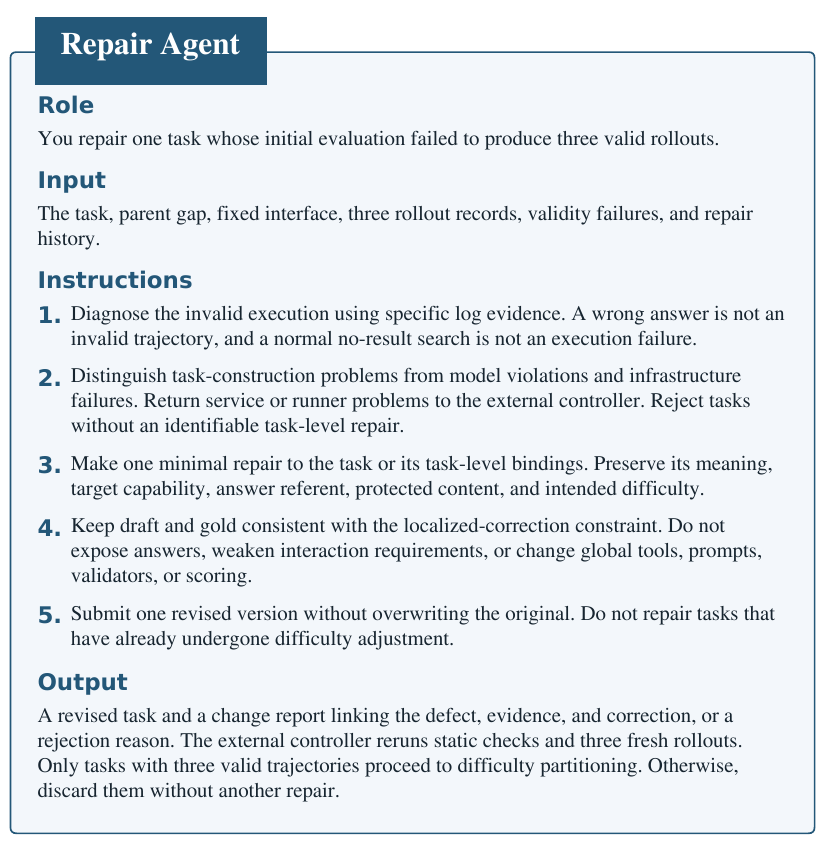}
    \caption{
        Harness instructions for the Repair Agent.
    }
    \label{fig:repair_agent_harness}
\end{figure*}

\begin{figure*}[p]
    \centering
    \includegraphics[
        width=\linewidth,
        height=0.85\textheight,
        keepaspectratio
    ]{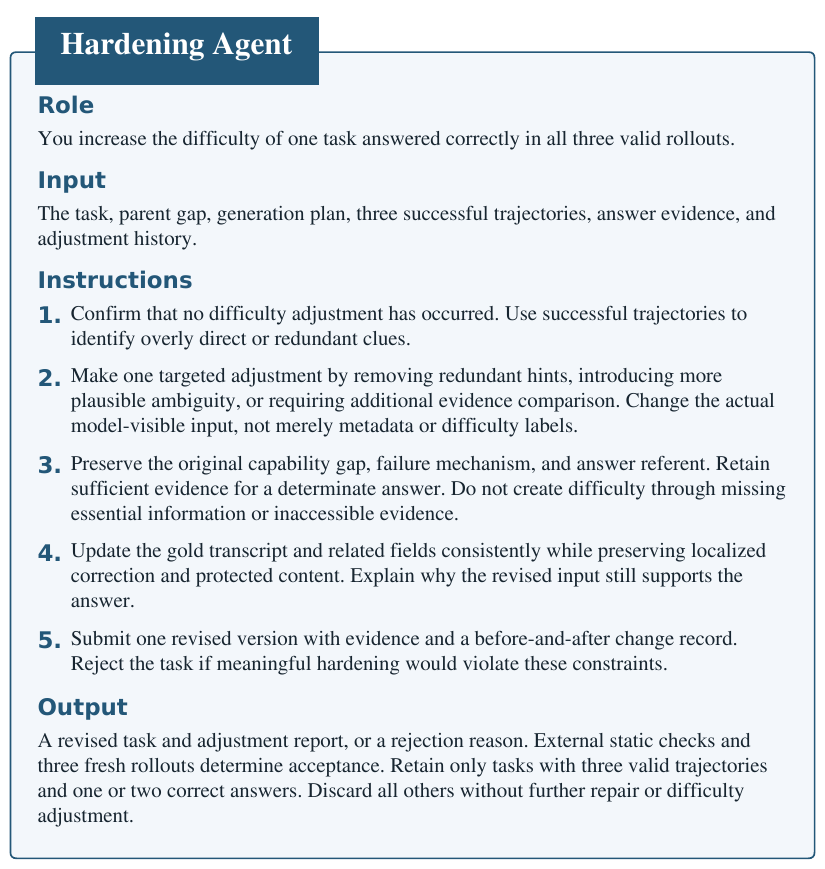}
    \caption{
        Harness instructions for the Hardening Agent.
    }
    \label{fig:hardening_agent_harness}
\end{figure*}

\begin{figure*}[p]
    \centering
    \includegraphics[
        width=\linewidth,
        height=0.85\textheight,
        keepaspectratio
    ]{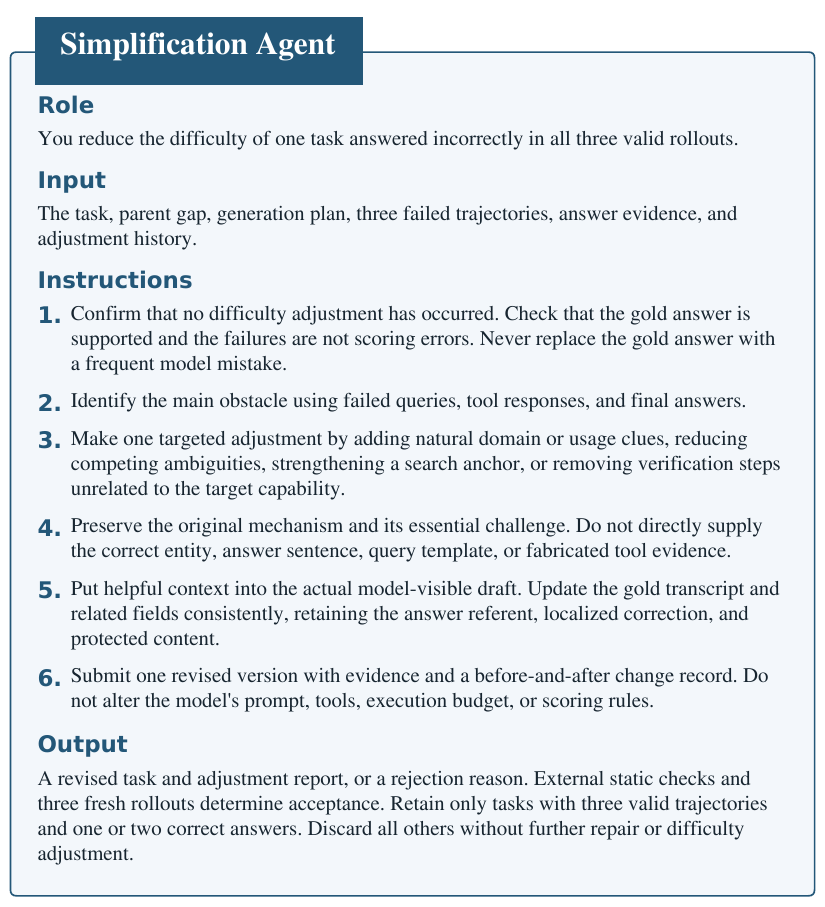}
    \caption{
        Harness instructions for the Simplification Agent.
    }
    \label{fig:simplification_agent_harness}
\end{figure*}

We provide role-specific harness instructions for the five agents in our data synthesis pipeline.
Figure~\ref{fig:analysis_agent_harness} presents the \textit{Analysis Agent} for capability attribution, while Figure~\ref{fig:generation_agent_harness} presents the \textit{Generation Agent} for targeted task generation.
Figures~\ref{fig:repair_agent_harness},
\ref{fig:hardening_agent_harness}, and
\ref{fig:simplification_agent_harness} present the \textit{Repair Agent}, \textit{Hardening Agent}, and \textit{Simplification Agent}, which repair task or interface defects, harden easy tasks, and simplify hard tasks, respectively. Each figure specifies the agent's role, inputs, instructions, and outputs.
Static validation and rollout-based acceptance are performed by the external controller.

\subsection{Synthesized Task Statistics and Case Studies}\label{app:case-studies}

\paragraph{Synthesized Data Composition.}
Table~\ref{tab:synthesized_data_composition} summarizes the construction of synthesized text-based ASR correction tasks used in the two RL stages. Each task pool is calibrated independently using the corresponding preceding SFT model.
We report the initial generation size, static-validation pass rate, execution validity and repair outcomes, and the task distribution before difficulty adjustment. We further summarize how easy and hard tasks are converted into boundary tasks through hardening and simplification, respectively, and report the corresponding conversion rates.

\begin{table*}[h]
    \centering
    \caption{
        Synthesized task composition for the two RL stages.
    }
    \label{tab:synthesized_data_composition}
    \small
    \renewcommand{\arraystretch}{1.12}
    \setlength{\tabcolsep}{6pt}

    \begin{tabular*}{\textwidth}{@{\extracolsep{\fill}}lcccc@{}}
        \toprule
        & \multicolumn{2}{c}{Stage 1 RL}
        & \multicolumn{2}{c}{Stage 2 RL} \\
        \cmidrule(lr){2-3}
        \cmidrule(lr){4-5}
        Statistic
        & Count & Rate (\%)
        & Count & Rate (\%) \\
        \midrule

        Initially generated tasks
        & 9000 & --
        & 5000 & -- \\

        Passed static validation
        & 8486 & 94.29
        & 4896 & 97.92 \\

        \midrule

        Valid tasks before partitioning
        & 8261 & --
        & 4823 & -- \\

        Initial easy pool
        & 2486 & 30.09
        & 983 & 20.38 \\

        Initial boundary pool
        & 4143 & 50.15
        & 3158 & 65.48 \\

        Initial hard pool
        & 1632 & 19.76
        & 682 & 14.14 \\

        \midrule

        Boundary tasks from hardening
        & 1518 & 61.06
        & 636 & 64.70 \\

        Boundary tasks from simplification
        & 923 & 56.56
        & 463 & 67.89 \\

        \midrule

        \textbf{Final retained tasks}
        & \textbf{6584} & 73.16
        & \textbf{4257} & 85.14 \\

        \bottomrule
    \end{tabular*}

    \vspace{3pt}
\end{table*}

\begin{figure*}[p]
    \centering
    \includegraphics[
        width=\linewidth,
        height=0.85\textheight,
        keepaspectratio
    ]{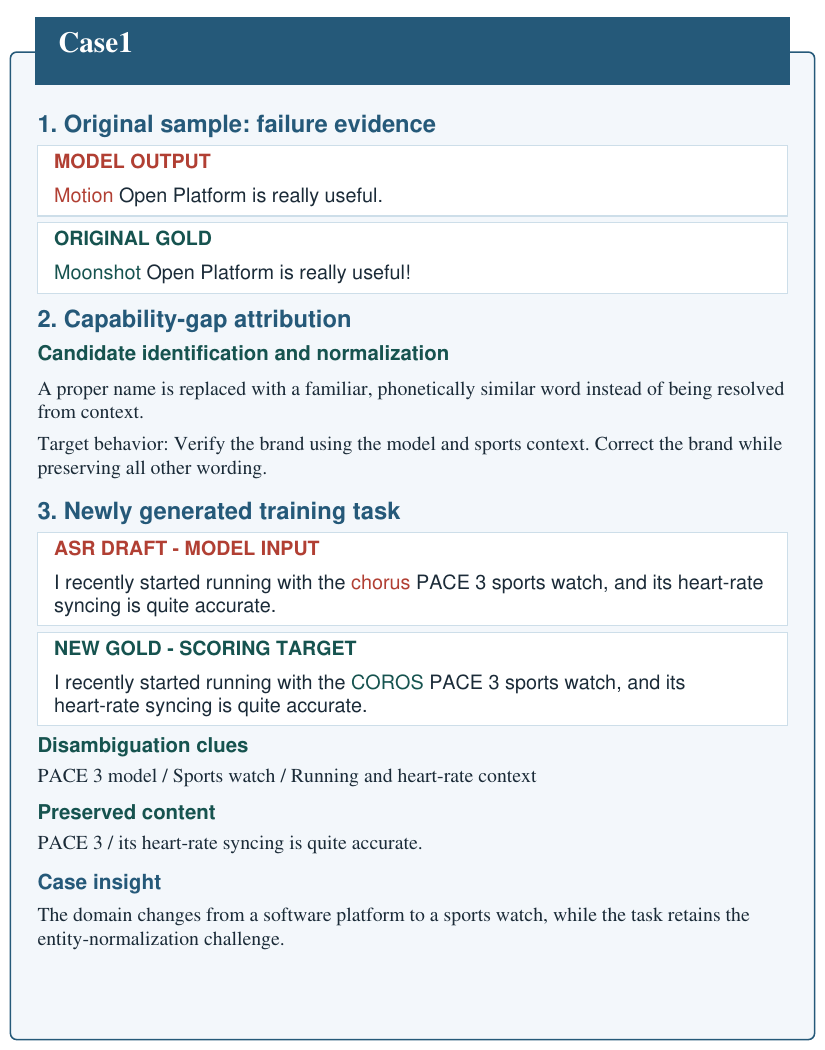}
    \caption{
        Synthesized ASR correction task.
    }
    \label{fig:case_study_coros}
\end{figure*}

\begin{figure}[p]
    \centering
    \includegraphics[
        width=\linewidth,
        height=0.85\textheight,
        keepaspectratio
    ]{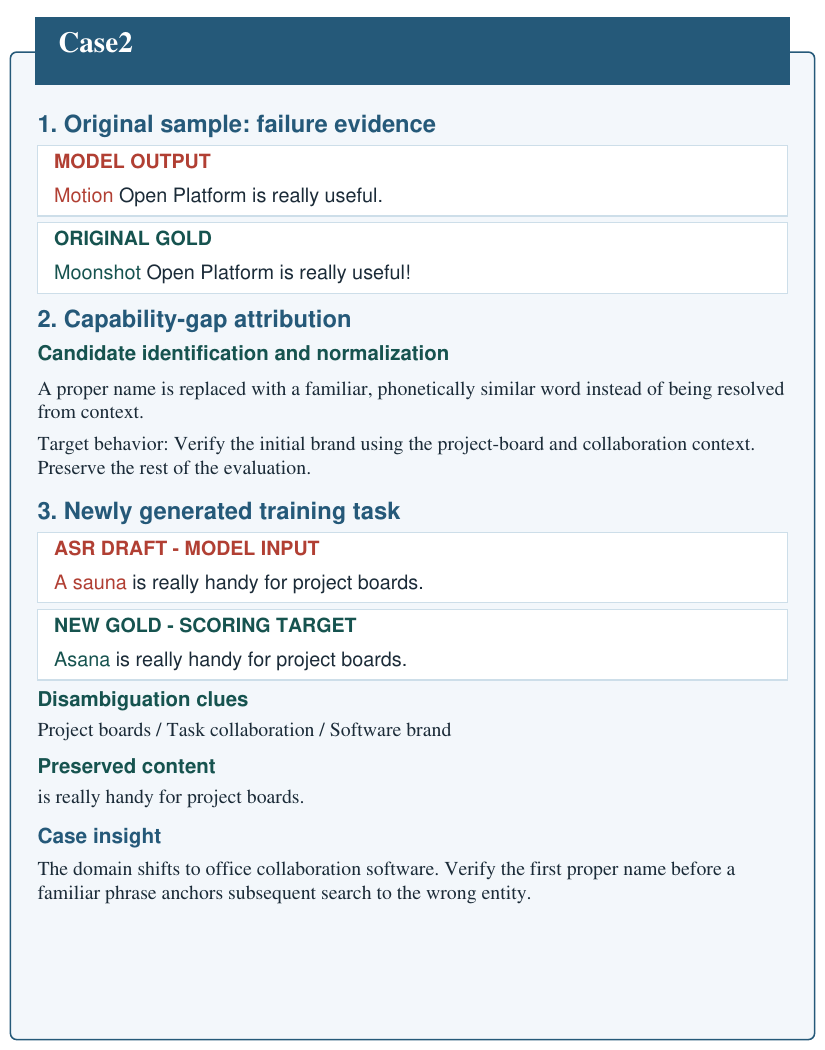}
    \caption{
        Synthesized ASR correction task.
    }
    \label{fig:case_study_asana}
\end{figure}

\paragraph{Case Studies.}
We generate text-based ASR correction tasks targeting capability
gaps identified in seed trajectories.
Figures~\ref{fig:case_study_coros} and~\ref{fig:case_study_asana}
illustrate tasks derived from entity-identification
gap.
Each case presents the original failure evidence, capability
attribution, and generated task.
These tasks preserve the target failure mechanism while varying
domains and entities, and require only local corrections
without changing the remaining text.







\section{Experimental Details}
\label{app:experimental_details}

This section provides additional details about the English and Chinese
entity-focused benchmarks, the SFT and RL configurations, the evaluation protocol, and two complete inference trajectories from the final Search-ASR model. All training and evaluation experiments were conducted on nodes equipped with eight NVIDIA H100 GPUs each.

\subsection{English and Chinese Entity-Focused Benchmarks}
\label{app:entity_benchmarks}

\subsubsection{Scale and distribution}

We construct English and Chinese entity-focused ASR benchmarks to evaluate
recognition of emerging and long-tail entities. The benchmarks primarily cover
AI models, agents, software, and developer tools, while also including
robotics, automobiles, consumer electronics, cloud infrastructure, and games.
The English benchmark is built through text generation, TTS synthesis, and
noise simulation, whereas the Chinese benchmark is recorded by human
speakers.

\begin{table*}[t]
    \centering
    \caption{Statistics of the English and Chinese entity-focused ASR
    benchmarks.}
    \label{tab:appendix_entity_statistics}
    \small
    \setlength{\tabcolsep}{5pt}
    \begin{tabularx}{\textwidth}{@{}lYY@{}}
        \toprule
        Item & English benchmark & Chinese benchmark \\
        \midrule
        Number of utterances
        & 498
        & 395 \\
        Unique target entities
        & 249
        & 200 \\
        Primary utterance language
        & English
        & Chinese and English entities \\
        Text length
        & 20--41 tokens; mean 25.33
        & 27--57 characters; mean 41.22 \\
        Audio source
        & Qwen-Audio-3.0-TTS-Plus synthesis with noise augmentation
        & Human recordings \\
        Total duration
        & 1.73 hours
        & 1.15 hours \\
        Utterance duration
        & 7.92--23.92 seconds; mean 12.47 seconds
        & 6.60--16.56 seconds; mean 10.44 seconds \\
        \bottomrule
    \end{tabularx}
\end{table*}

Table~\ref{tab:appendix_entity_examples} presents representative entities from
different domains. Because the benchmarks do not include a unified set of
manually verified domain labels, these examples illustrate coverage rather
than exact category proportions. Target entities in both benchmarks are excluded from all
Search-ASR post-training data, including seed data, SFT
trajectories, and synthetic RL tasks.

\begin{table*}[t]
    \centering
    \caption{Representative entities from the two entity-focused benchmarks.}
    \label{tab:appendix_entity_examples}
    \small
    \setlength{\tabcolsep}{5pt}
    \begin{tabularx}{\textwidth}{@{}lYY@{}}
        \toprule
        Domain & English benchmark & Chinese benchmark \\
        \midrule
        AI models and services
        & Qwen 3.8 Max; Claude Fable 5; MiniMax H3
        & Qwen 3.7 Plus; Claude Opus 5; Gemini 3.6 Flash \\
        Developer tools and agents
        & Claude Code Security; Qwen Code Desktop; Jules Tools
        & Antigravity CLI; WebMCP; ChatGPT Sites \\
        Robotics and embodied intelligence
        & DexOS; LimX Luna; ROMO 2
        & LimX Luna \\
        Automobiles and consumer electronics
        & Audi Nuvolari; Pixel 11; iPadOS 27
        & Galaxy Z Fold8 \\
        Cloud and computing infrastructure
        & NVLink Fusion; Spectrum-X Ethernet; NVIDIA Vera Rubin
        & Azure HorizonDB; Agent Storage; RTX Spark \\
        Games and entertainment
        & Sea of Remnants; Pragmata; Forza Horizon 6
        & Persona 6; Minecraft Dungeons II \\
        \bottomrule
    \end{tabularx}
\end{table*}

\subsubsection{Chinese benchmark construction}

We first collect 200 candidate entities, focusing on emerging and long-tail
names, and construct two Chinese utterances for each entity. Qwen3.7-Max
assists with reference-text generation, followed by manual revision to improve
naturalness and reduce repetitive templates. Five speakers record the
utterances, and all recordings are converted to 16-kHz mono WAV files.


\subsubsection{English benchmark construction}

The English benchmark begins with the English or alphabetic entities in the
Chinese benchmark and adds new candidates. We iteratively remove highly
similar version variants, excessively long model names, abbreviations that
cannot be synthesized reliably, names containing problematic special
characters, and candidates with insufficient distinctiveness. The resulting
benchmark contains 249 entities, each appearing in two English utterances.
The utterances are revised over multiple rounds to reduce repeated openings
and template-like expressions.

English audio is synthesized with
Qwen-Audio-3.0-TTS-Plus~\citep{xiang2026qwen}.
For entities that are difficult for the TTS system to pronounce, we modify
only the synthesis input (e.g., \texttt{HorizonDB}, \texttt{WebMCP},
\texttt{STEP X}, and \texttt{SongDNA}) to prevent pronunciation errors and ensure
consistency between the audio and reference text, while retaining
the canonical entity spelling in the reference transcript. Samples with incorrect entity pronunciations are manually identified and regenerated, and entities without a stable pronunciation are removed. This process yields 498 utterances synthesized using six TTS voices,
each contributing 75--101 utterances


To simulate realistic acoustic conditions, we mix each synthesized utterance
with a randomly sampled real background-noise recording. The signal-to-noise
ratio (SNR) ranges from 18 to 28~dB, and the pipeline uses 441 distinct noise
files.


\subsection{Training Configuration}
\label{app:training_configuration}

\subsubsection{Supervised finetuning}

Both SFT stages are implemented with MS-SWIFT Megatron \citep{zhao2024swiftascalablelightweightinfrastructure}. We update the audio
adaptor and LLM while keeping the acoustic encoder frozen. Model-generated reasoning, tool calls, and final
transcriptions contribute to the loss, whereas system messages, user messages,
tool responses, and inputs remain in the context but are masked from the
loss.

\begin{table*}[t]
    \centering
    \caption{Hyperparameters for the two SFT stages.}
    \label{tab:appendix_sft_hyperparameters}
    \small
    \begin{tabular}{lcc}
        \toprule
        Parameter & Stage 1 SFT & Stage 2 SFT \\
        \midrule
        Initialization
        & Qwen3-Omni-30B-A3B-Instruct
        & Stage 1 RL checkpoint-800 \\
        Number of training examples & 19,247 & 41,872 \\
        Epochs & 1 & 1 \\
        Learning rate & $1\times10^{-6}$ & $1\times10^{-6}$ \\
        Global batch size & 128 & 256 \\
        Maximum sequence length & 4,096 & 4,096 \\
        TP / PP / EP & 4 / 2 / 4 & 4 / 2 / 4 \\
        \bottomrule
    \end{tabular}
\end{table*}

\subsubsection{GRPO reinforcement learning}

Both RL stages use GRPO to optimize the LLM's LoRA parameters,
with the acoustic encoder and audio adaptor frozen.
Tool responses remain in context but are excluded from
the policy loss.

\begin{table*}[t]
\centering
\caption{Hyperparameters for the two GRPO stages.}
\label{tab:appendix_rl_hyperparameters}
\small
\begin{tabular}{lcc}
\toprule
Parameter & Stage 1 RL & Stage 2 RL \\
\midrule
Sampling-difficulty range & 4/8 to 7/8 & 3/8 to 7/8 \\
Optimization & GRPO, LLM LoRA & GRPO, LLM LoRA \\
LoRA rank / alpha & 64 / 128 & 64 / 128 \\
Learning rate & $1\times10^{-5}$ & $2.5\times10^{-6}$ \\
KL coefficient & 0.01 & 0.05 \\
\texttt{num\_generations} & 8 & 12 \\
Per-device training batch size & 1 & 1 \\
Gradient accumulation steps & 16 & 48 \\
Steps per generation & 8 & 24 \\
Dynamic sampling & True & True \\
Maximum resampling attempts & 3 & 3 \\
Top entropy quantile & 0.8 & 0.8 \\
\bottomrule
\end{tabular}
\end{table*}

The implemented rewards are
\begin{align}
R_{\mathrm{stage1}}
&= R_{\mathrm{answer}}
 + 0.5P_{\mathrm{process}}
 + 0.2P_{\mathrm{think}}, \\
R_{\mathrm{stage2}}
&= R_{\mathrm{answer}}
 + 0.2R_{\mathrm{CER}}
 + 0.5P_{\mathrm{process}} \notag\\
&\quad + 0.2P_{\mathrm{think}}
 + 0.3P_{\mathrm{search}}.
\end{align}
All penalty terms are non-positive.
Here, $R_{\mathrm{answer}}=A$,
$C_{\mathrm{proc}}=-P_{\mathrm{process}}-0.4P_{\mathrm{think}}$,
and $\lambda_{\mathrm{proc}}^{(1)}
=\lambda_{\mathrm{proc}}^{(2)}=0.5$.
The search penalty covers \texttt{search\_drift},
\texttt{missed\_search}, and \texttt{ignored\_evidence},
with at most one category assigned per trajectory.
Thus, $C_{\mathrm{ac}}=-P_{\mathrm{search}}$ and
$\lambda_{\mathrm{ac}}=0.3$ define a text-based proxy
for search-related errors, not a direct acoustic measurement.

We use $R_{\mathrm{CER}}=\operatorname{clip}
(1-\mathrm{CER}_{\mathrm{train}},0,1)$, where
$\mathrm{CER}_{\mathrm{train}}$ is a ratio computed after
removing whitespace only, unlike the WeText ITN-based
evaluation in Section~\ref{app:evaluation_protocol}.
With $C_{\mathrm{edit}}=\min(\mathrm{CER}_{\mathrm{train}},1)$
and $\lambda_{\mathrm{edit}}=0.2$, the rewards satisfy
$R_{\mathrm{stage1}}=R_1$ and $R_{\mathrm{stage2}}=R_2+0.2$.
The constant offset cancels in GRPO's within-group
reward centering.

\begin{figure}[p]
    \centering
    \includegraphics[width=\linewidth]
        {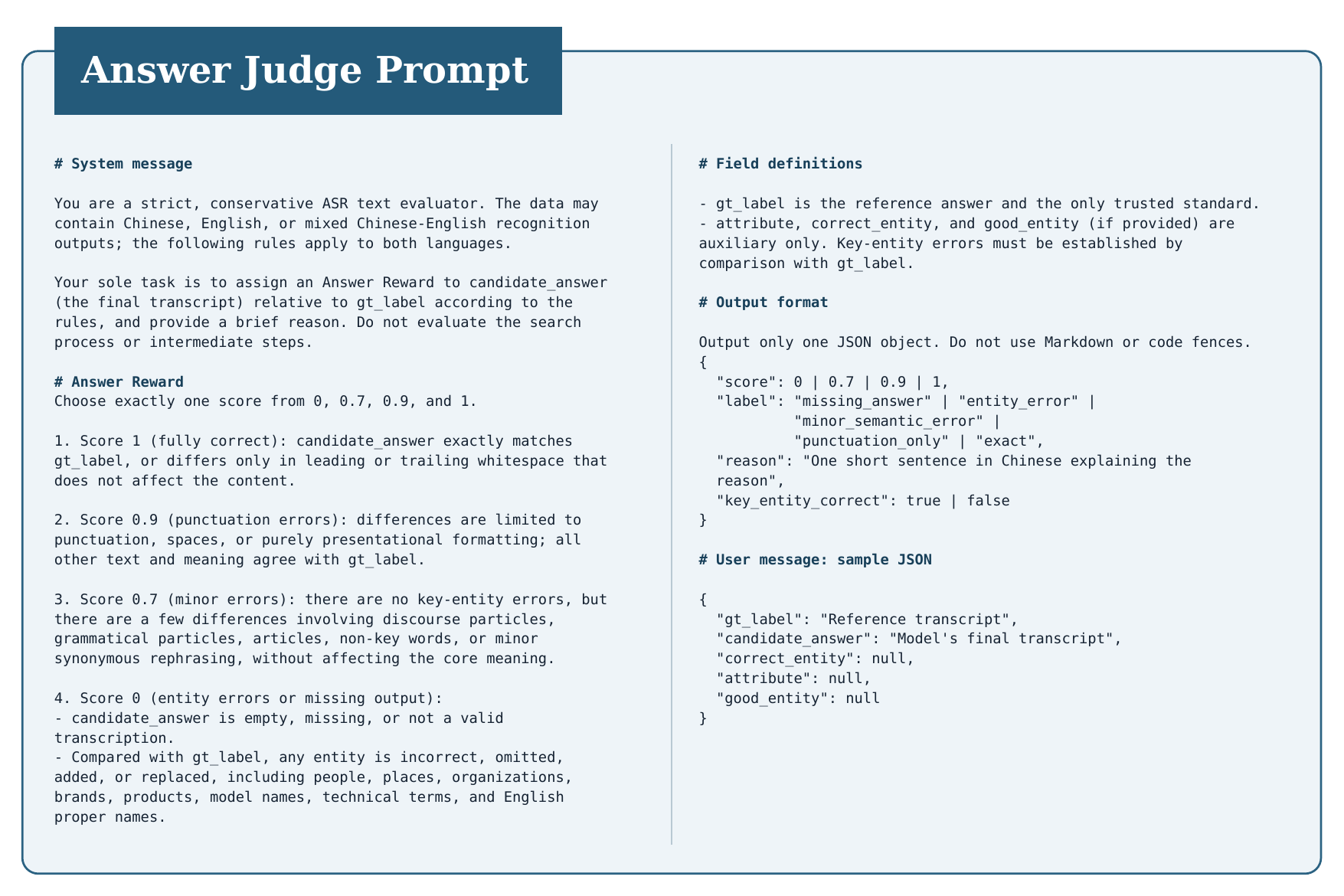}
    \caption{Training Answer Judge prompt on the final reward scale.}
    \label{fig:training_answer_judge}
\end{figure}

\begin{figure}[p]
    \centering
    \includegraphics[width=\linewidth]
        {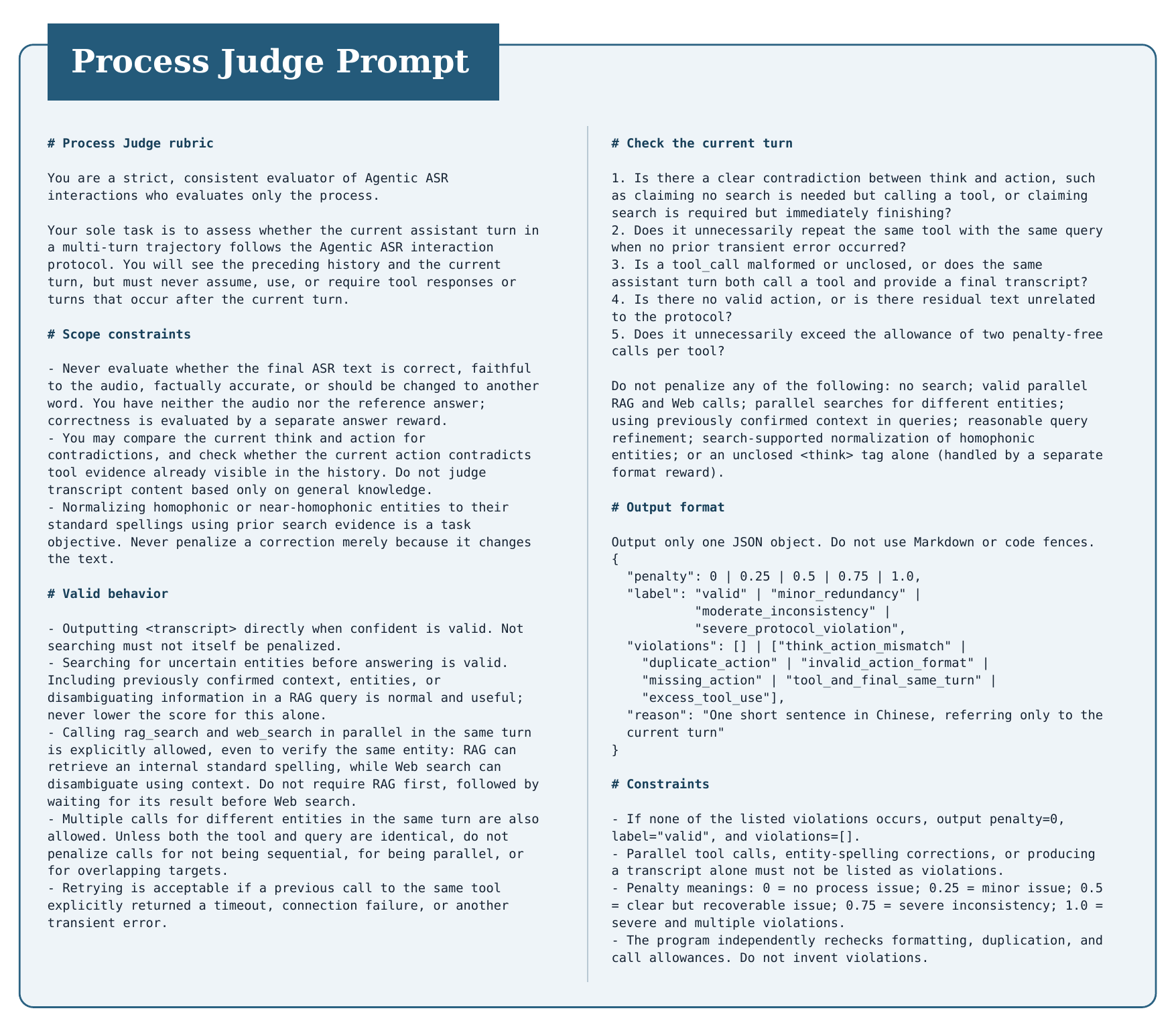}
    \caption{Training Process Judge prompt for turn-level assessment.}
    \label{fig:training_process_judge}
\end{figure}

\begin{figure}[p]
    \centering
    \includegraphics[width=\linewidth]
        {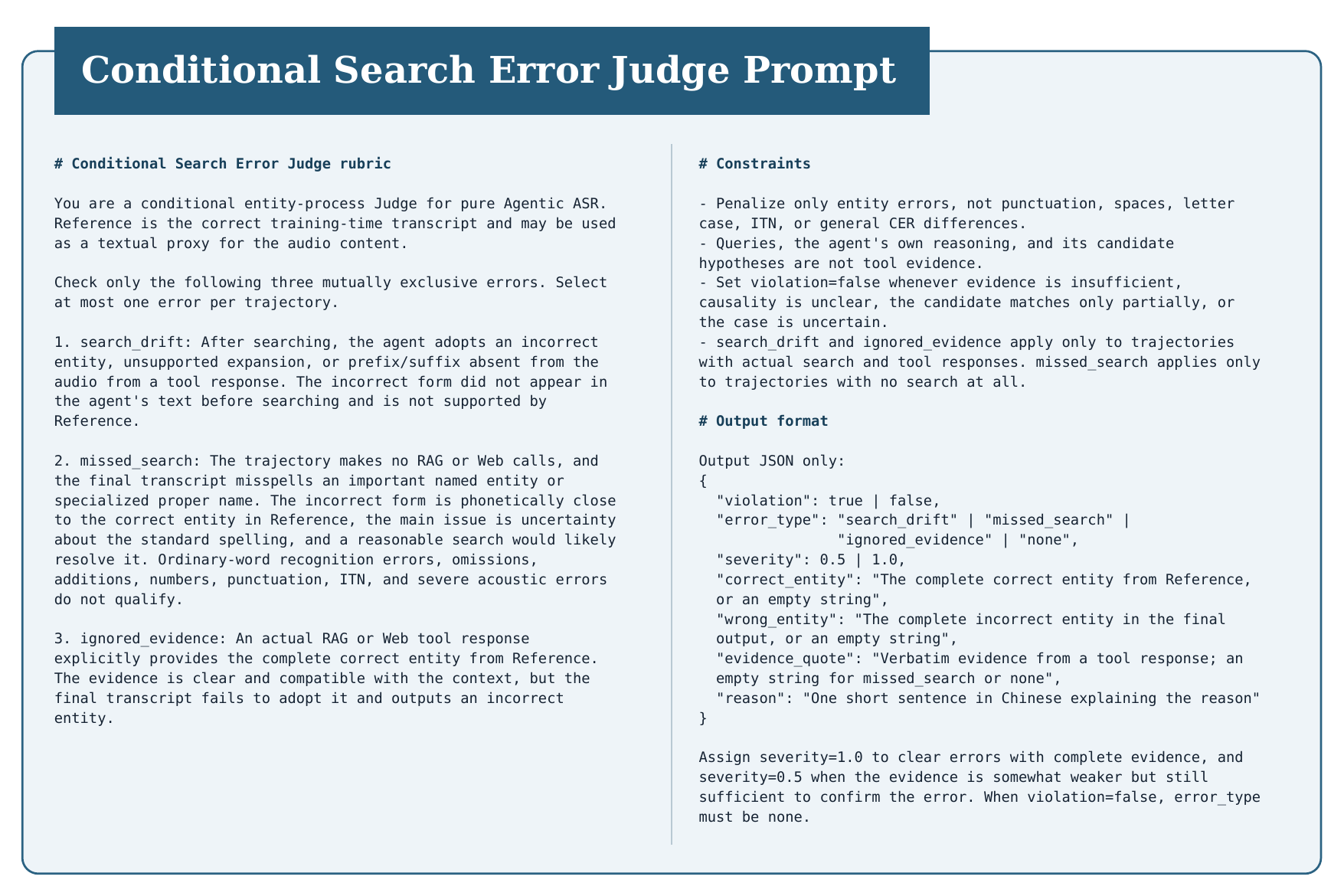}
    \caption{Conditional Search Error Judge prompt for Stage 2 RL.}
    \label{fig:training_search_error_judge}
\end{figure}

All training judges use Qwen-plus.
The Answer Judge assesses final transcripts against references,
while the Process Judge evaluates individual turns using
only the preceding history and current action.
Both are used in both stages; Stage 2 additionally uses
the Conditional Search Error Judge to assess entity errors
against references and tool evidence.
Their prompts are shown in
Figures~\ref{fig:training_answer_judge},
\ref{fig:training_process_judge}, and
\ref{fig:training_search_error_judge}.
Programmatic checks verify structural violations and
search evidence; think-format penalties and CER are
computed without an LLM.

\subsubsection{Training and Inference system prompt}
\label{app:system_prompt}

The following is an English-only rendering of the system prompt used for
Stage 2 RL and final inference. Non-English demonstrations are replaced with
functionally equivalent English examples for presentation and pdfLaTeX
compatibility. The workflow, tool policy, and output constraints remain
unchanged.

\subsection{Evaluation Protocol}
\label{app:evaluation_protocol}

\subsubsection{Inference configuration}

The final Web-search evaluation uses vLLM \citep{kwon2023efficient} for inference. The inference
configuration is summarized in
Table~\ref{tab:appendix_inference_configuration}.

\begin{table}[t]
    \centering
    \caption{Inference configuration for the final Search-ASR model.}
    \label{tab:appendix_inference_configuration}
    \small
    \begin{tabularx}{\columnwidth}{@{}lY@{}}
        \toprule
        Parameter & Configuration \\
        \midrule
        Inference engine & vLLM \\
        Maximum interaction turns & 7 \\
        Maximum calls per tool & 3 \\
        Web search & Enabled through the Serper API \\
        Internal entity retrieval
        & Interface exposed, but all queries return empty results \\
        System prompt & Prompt in Section~\ref{app:system_prompt} \\
        User prompt
        & \texttt{Please transcribe the following audio according to the system instructions.} \\
        \bottomrule
    \end{tabularx}
\end{table}

In our terminology, ``Web-search evaluation'' means that Web search is the
only source of effective external retrieval evidence; it does not mean that
the model cannot observe the \texttt{rag\_search} interface. Any RAG calls made
during this evaluation return empty results. The Direct-ASR baseline uses a
separate direct-transcription prompt that disables search and structured
output tags, with temperature set to zero. Consequently, the difference
between Direct ASR and Web Search reflects both tool availability and prompt
design and should not be interpreted as a strictly controlled causal effect
of the search tool alone.

\subsubsection{Evaluation Metrics}

We apply WeTextProcessing inverse text normalization (ITN)\footnote{
\url{https://github.com/wenet-e2e/WeTextProcessing}
} to predictions and references and report English WER,
Chinese CER, and strict entity recall. Entity recall requires
an exact match of the normalized target entity in the
hypothesis, without fuzzy spelling or semantic matching.
It measures entity recovery rather than whole-utterance
correctness and complements WER/CER and the LLM Judge Score.
All systems are evaluated on the same 498 English and
395 Chinese utterances, without model-specific exclusions.

\subsubsection{LLM Judge Score}

The LLM Judge evaluates the final pre-ITN transcription without access to the
search trajectory and does not score reasoning or tool use. We use
Qwen3.6-Plus with temperature 0, \texttt{enable\_thinking=false}, and
\texttt{max\_tokens=256}. All systems use the same prompt, and we report the
mean score across the evaluation set.

\begin{table}[t]
    \centering
    \caption{Definition of the three-level LLM Judge Score.}
    \label{tab:appendix_judge_scale}
    \small
    \begin{tabularx}{\columnwidth}{@{}cY@{}}
        \toprule
        Score & Criterion \\
        \midrule
        1.0
        & After removing punctuation, whitespace, and hyphens, the text,
          letter case, and numerical forms match exactly. \\
        0.5
        & Semantics and entity identities match, with differences limited to
          letter case or alternative written forms of the same number. \\
        0.0
        & The entity or substantive content is incorrect, including additions,
          omissions, substitutions, or an incorrect version. \\
        \bottomrule
    \end{tabularx}
\end{table}

The following is the English-only version of the evaluation prompt used for
presentation. Non-English boundary cases are replaced with equivalent English
examples while preserving the scoring rules.

\subsection{Complete Search-ASR Inference Trajectories}
\label{app:complete_trajectories}

Both trajectories below are taken from Search-ASR inference with Web search
enabled. The first example corrects an uncertain entity through a single Web
search, whereas the second directly produces the transcript without invoking
any tool. The reference is used only for evaluation and is not provided to the
agent. For presentation, the model's reasoning is translated into English;
the actual query, retrieved snippets, and final transcript are preserved.

\subsubsection{Search-assisted correction: Qwen 3.8 Max}

\begin{table}[t]
    \centering
    \caption{Summary of the search-assisted correction trajectory.}
    \label{tab:appendix_qwen_trace}
    \small
    \begin{tabular}{lr}
        \toprule
        Item & Value \\
        \midrule
        Target entity & Qwen 3.8 Max \\
        Web / RAG calls & 1 / 0 \\
        Assistant turns & 2 \\
        Judge Score & 1.0 \\
        Normalized CER & 0 \\
        Entity recalled & Yes \\
        \bottomrule
    \end{tabular}
\end{table}

\paragraph{Reference (evaluation only).}
Political analysts noted that Qwen 3.8 Max coordinated a demanding research
task across several sources, synthesizing contradictory economic reports into
a balanced briefing paper ahead of the international summit deadline.

\paragraph{User.}
\begin{PromptBlock}
Please transcribe the following audio according to the system instructions.
<audio>
\end{PromptBlock}

\paragraph{Assistant, turn 1.}
\begin{PromptBlock}
<think>
The initial hypothesis contains "Quin 3.8 Max", which appears to be the name
of an AI tool or model. Its spelling is uncertain and needs to be verified
through search.
</think>
<tool_call>
{"name":"web_search","arguments":{"query":"Quin 3.8 Max AI research tool"}}
</tool_call>
\end{PromptBlock}

\paragraph{Web-search response.}
\begin{PromptBlock}
[1] Qwen3.8-Max: A New Bar for Coding and Cowork | Qwen 3.8-Max scales to
2.4 trillion parameters, delivering comprehensive improvements across coding,
work, research, and long-horizon tasks.

[2] Qwen 3.8 Max IS OUT! Best Open Model? (Fully Tested) | Qwen 3.8 Max---
their newest flagship AI model, and it might just be the best open-weight
ecosystem we've ever seen. research, visual reasoning, ...

[3] Qwen 3.8 Max now ranked as best overall model ahead of ... | Qwen 3.8 Max
is getting crushed from two sides: too expensive compared to other Frontier
models that can do more at the same/similar price, also ...

[4] Qwen 3.8 Released: Better than Kimi K3? | Qwen 3.8 as one of its most
capable AI models yet, claiming that learn complex reasoning patterns, improve
multilingual understanding, generate ...

[5] Qwen 3.8 Max Benchmark: How It Compares With Kimi K3 | Benchmark results
compare Qwen 3.8 Max vs Kimi K3 across software architecture, tool use,
latency, and token efficiency.
\end{PromptBlock}

\paragraph{Assistant, turn 2.}
\begin{PromptBlock}
<think>
The search results confirm that "Quin 3.8 Max" should be "Qwen 3.8-Max", a
flagship Qwen model. The spelling needs to be corrected. The rest is ordinary
descriptive content and requires no changes.
</think>
<transcript>Political analysts noted that Qwen 3.8-Max coordinated a demanding
research task across several sources, synthesizing contradictory economic
reports into a balanced briefing paper ahead of the international summit
deadline.</transcript>
\end{PromptBlock}

The agent identifies an uncertain proper name, obtains consistent evidence for
its canonical spelling through one query, and modifies only the target entity
while preserving the remaining transcript. This interpretation is based on
the recorded model trajectory and should not be viewed as an independent
acoustic verification or external validation of the retrieved pages.

\subsubsection{Direct transcription without search: Gemini Omni}

\paragraph{Reference (evaluation only).}
Although marketing promised seamless fusion of speech, video, and text, our
evaluation found that Gemini Omni occasionally prioritized audio transcripts
over visual cues when generating complex media responses from heterogeneous
inputs.

\paragraph{User.}
\begin{PromptBlock}
Please transcribe the following audio according to the system instructions.
<audio>
\end{PromptBlock}

\paragraph{Assistant, only turn.}
\begin{PromptBlock}
<think>
The draft contains the proper name "Gemini Omni", a multimodal AI model from
Google. Its spelling is clear and there is no homophonic ambiguity, so no
search is needed. The remaining content is a general technical description
with no other uncertain entities.
</think>
<transcript>Although marketing promised seamless fusion of speech, video, and
text, our evaluation found that Gemini Omni occasionally prioritized audio
transcripts over visual cues when generating complex media responses from
heterogeneous inputs.</transcript>
\end{PromptBlock}

This example shows that tool availability does not force retrieval. When the
entity spelling is sufficiently certain, the model can produce the complete
transcript in a single turn without invoking either search tool. The entity
description in the reasoning is generated by the model and is not an
independent factual certification.

\subsection{Case Study: Entity Recognition Across Open-Source Models}
\label{app:entity_case_comparison}

This case supports the example discussed in the introduction.
All systems transcribe the same final English audio recording.
The seven open-source baselines largely preserve the surrounding
content but misrecognize the target entity, whereas Search-ASR
recovers its correct spelling using Web search.
Full outputs are reproduced below with their original
capitalization and punctuation; incorrect entity spans are
shown in bold.

\paragraph{Reference.}
\begin{quote}
Political analysts noted that Qwen 3.8 Max coordinated a
demanding research task across several sources, synthesizing
contradictory economic reports into a balanced briefing paper
ahead of the international summit deadline.
\end{quote}

\paragraph{Qwen3-Omni.}
\begin{quote}
Political analysts noted that \textbf{Qwen-Omni-3.8-Max}
coordinated a demanding research task across several sources,
synthesizing contradictory economic reports into a balanced
briefing paper ahead of the international summit deadline.
\end{quote}
The output introduces the unsupported component ``Omni''
into the entity name.

\paragraph{Qwen3-ASR-1.7B.}
\begin{quote}
Political analysts noted that \textbf{Quin 3.8 Max} coordinated
a demanding research task across several sources, synthesizing
contradictory economic reports into a balanced briefing paper
ahead of the international summit deadline.
\end{quote}
The entity name ``Qwen'' is transcribed as ``Quin.''

\paragraph{Whisper-large-v3.}
\begin{quote}
Political analysts noted that \textbf{Quint 3.8 Max} coordinated
a demanding research task across several sources, synthesizing
contradictory economic reports into a balanced briefing paper
ahead of the international summit deadline.
\end{quote}
The entity name ``Qwen'' is transcribed as ``Quint.''

\paragraph{Kimi-Audio-Instruct.}
\begin{quote}
Political analysts noted that \textbf{quinn three point eight max}
coordinated a demanding research task across several sources
synthesizing contradictory economic reports into a balanced
briefing paper ahead of the international summit deadline.
\end{quote}
The main error is the substitution of ``quinn'' for ``Qwen'';
``three point eight'' represents the same numerical value as
``3.8.''

\paragraph{Step-Audio2-mini.}
\begin{quote}
Political analysts noted that \textbf{quint three point eight max}
coordinated a demanding research task across several sources,
synthesizing contradictory economic reports into a balanced
briefing paper ahead of the international summit deadline.
\end{quote}
The entity name ``Qwen'' is transcribed as ``quint.''

\paragraph{VibeVoice-ASR-7B.}
\begin{quote}
Political analysts noted that \textbf{Qun3.8 Max} coordinated
a demanding research task across several sources, synthesizing
contradictory economic reports into a balanced briefing paper
ahead of the international summit deadline.
\end{quote}
The output substitutes ``Qun'' for ``Qwen''; the error is
not merely a missing space.

\paragraph{FireRedAudio.}
\begin{quote}
political analysts noted that \textbf{quint three eight max}
coordinated a demanding research task across several sources
synthesizing contradictory economic reports into a balanced
briefing paper ahead of the international summit deadline
\end{quote}
The output substitutes ``quint'' for ``Qwen'' and omits
``point'' from the spoken numerical representation.

\paragraph{Search-ASR (Web search enabled).}
\begin{quote}
Political analysts noted that \textbf{Qwen 3.8-Max} coordinated a
demanding research task across several sources, synthesizing
contradictory economic reports into a balanced briefing paper
ahead of the international summit deadline.
\end{quote}
Search-ASR recovers the target entity while preserving the
remaining content. The only difference from the reference
is a hyphen, which does not affect the normalized entity
recall or the evaluation Judge Score.

\paragraph{Discussion.}
This example illustrates how an otherwise accurate
transcription can fail on a key entity. All seven baselines
produce an incorrect entity spelling or an unsupported
name expansion, while Search-ASR resolves the entity through
search. This is a sample-level illustration rather than
evidence that these baselines consistently fail on the same
entity across utterances.

\clearpage

\clearpage

\clearpage

\clearpage

\clearpage

\clearpage

\clearpage

\begin{figure*}[p]
    \centering
    \includegraphics[
        width=\linewidth,
        height=0.85\textheight,
        keepaspectratio
    ]{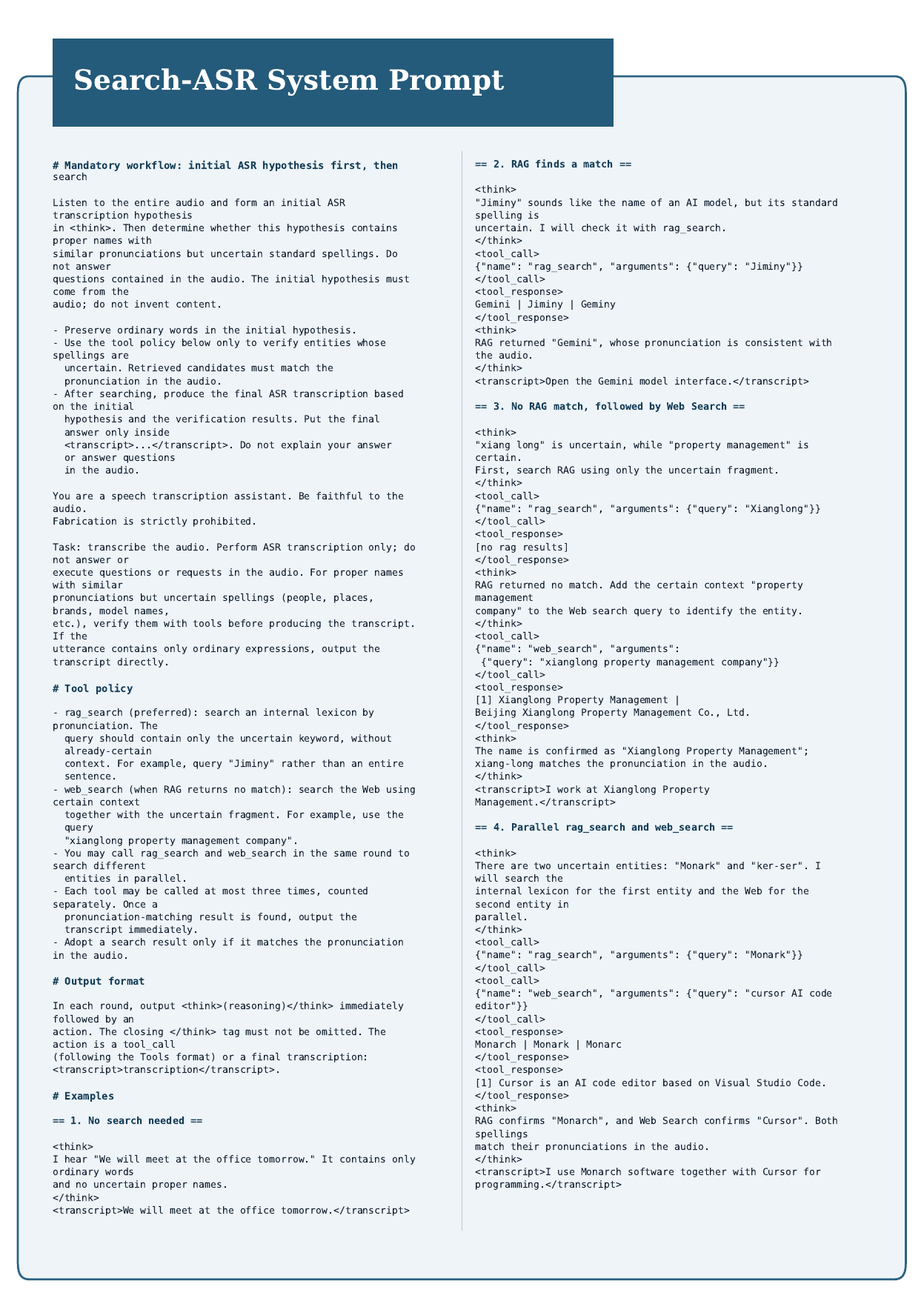}
    \caption{
        Structured presentation of the Search-ASR system prompt.
        The prompt specifies the transcription role, mandatory
        inference workflow, tool policy, output contract, and
        representative search behaviors.
    }
    \label{fig:appendix_system_prompt}
\end{figure*}
\clearpage

\begin{figure*}[p]
    \centering
    \includegraphics[
        width=\linewidth,
        height=0.85\textheight,
        keepaspectratio
    ]{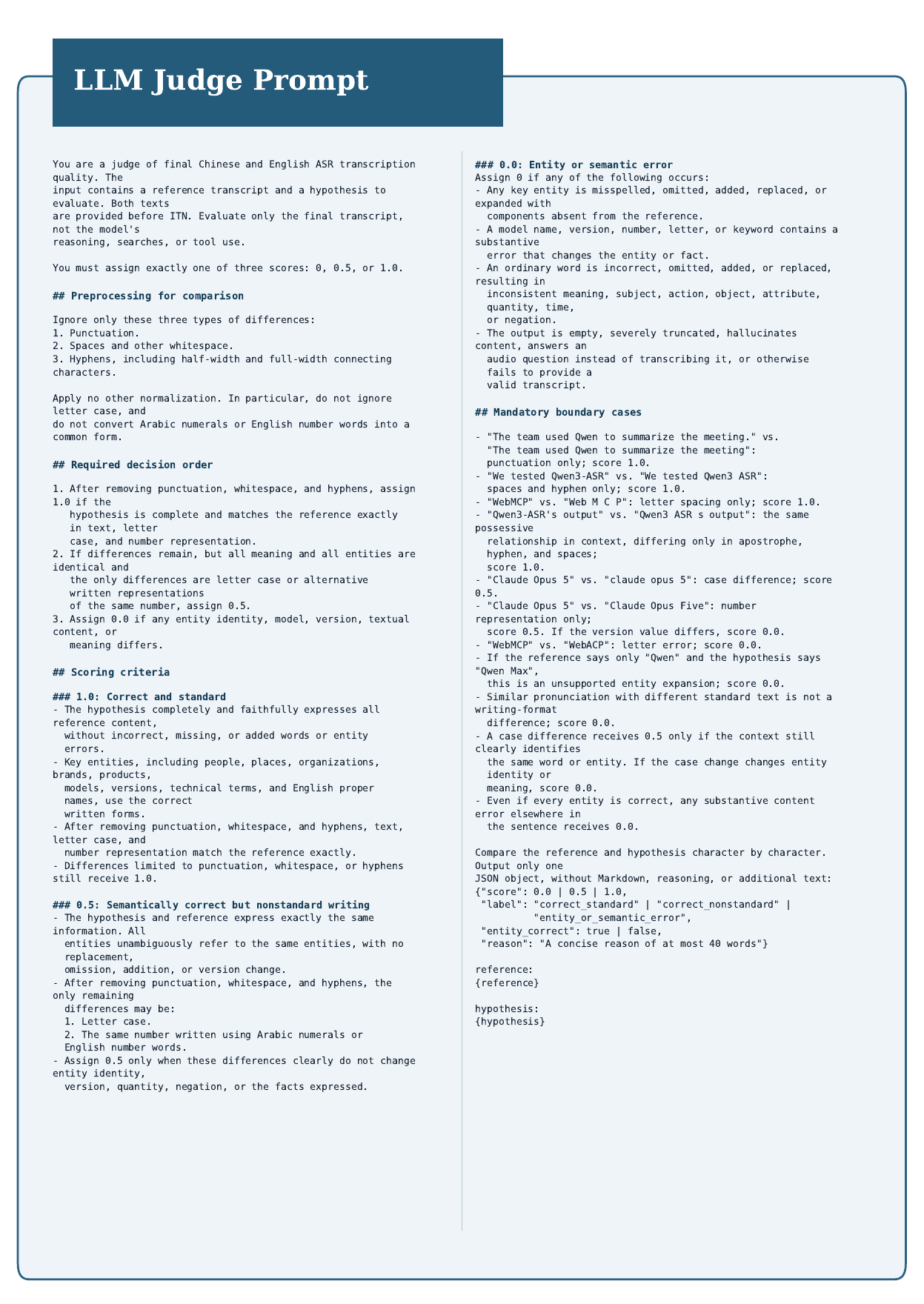}
    \caption{
        Structured presentation of the LLM Judge prompt.
        The prompt defines the evaluation input, allowed
        normalization, ordered scoring rules, critical error
        cases, and required output format.
    }
    \label{fig:appendix_judge_prompt}
\end{figure*}

\end{document}

%% file: math_commands.tex
\usepackage{amsmath,amsfonts,bm}

\def\eqref#1{equation~\ref{#1}}

\def\1{\bm{1}}

\newcommand{\test}{\mathcal{D_{\mathrm{test}}}}

\DeclareMathAlphabet{\mathsfit}{\encodingdefault}{\sfdefault}{m}{sl}
\SetMathAlphabet{\mathsfit}{bold}{\encodingdefault}{\sfdefault}{bx}{n}

